\documentclass{article}
\PassOptionsToPackage{numbers,square,sort&compress}{natbib}
\usepackage[preprint]{neurips_2026}
\usepackage[utf8]{inputenc}
\usepackage[T1]{fontenc}
\usepackage{amsmath,amssymb,graphicx,booktabs,array}
\usepackage{url}
\usepackage{flafter}
\newcommand{\doi}[1]{doi:\,\url{#1}}

\title{Where does learning beat classical solvers on long-range interactions?\\
An equal-accuracy frontier across seven cases}
\author{Denis Gueyffier\\
Direction Scientifique G\'en\'erale, ONERA\\
Institut Polytechnique de Paris, Palaiseau, France\\
\texttt{denis.gueyffier@onera.fr}}

\begin{document}
\maketitle

\begin{abstract}
Learned models of partial differential equations are often reported to be much faster than classical solvers, but
against weak baselines. We ask where, at equal accuracy, a learned model of long-range interactions beats a classical
solver that we first strengthened. We compare them over seven two-dimensional cases in radiative transfer, Helmholtz problems, multiple scattering and flows around groups
of cylinders, at errors of 1 to 20\%, timed on one CPU core under frozen protocols. Where the
classical solver can reuse its kernel (transmission tables, factorization, T-matrices), learned models, trained in four such cases of
six, are at best 2.6 times faster with one query per medium; more queries per medium lower this ratio. Where it must
recompute a nonlinear flow for each new configuration, a
network that predicts the mean drag in groups of cylinders at $\mathrm{Re} = 40$ is about 700 times faster, at equal
accuracy, than the steady body-fitted finite-element solver that labelled its data. It repays labels and training after about 3,600 queries. Strengthening our baselines divided three earlier speed-ups by 5.1 to about 70, at fixed references. Among the attention models tested, a hierarchical one with a decay law in its scores is the most accurate at
equal cost, but no faster than the classical solver with the same structure. Reuse is a diagnostic, not a proven dividing line: output and equations change too. The resulting rule predicted the
cost of two unseen cases, not the learned accuracy: at $\mathrm{Re} = 100$, models trained on 200 groups missed our 10\% target. Trained on 1,600 groups labelled by an unsteady body-fitted solver, networks with and without a learned steady base
err by 7.7 and 8.3\% on fresh groups of 8 and
are about 5,000 to 10,000 times faster than this solver. Cheap steady solutions corrected by a network trained on the
same labels are about as accurate, but 300 to 600 times slower.
\end{abstract}

\section{Introduction}
\label{sec:intro}

\noindent\textbf{Research question.} \emph{At equal accuracy, against a classical solver made as fast as we could,
where does a learned model of long-range interactions pay?}

\medskip
\noindent Design loops evaluate long-range interactions for thousands of configurations: bodies placed in a flow, scatterers in
an array, sources in a heterogeneous medium. Learned surrogates of partial differential equations are often reported
to be orders of magnitude faster than classical solvers. A review of such claims for fluid-related equations found that 79\% of the papers that report beating a standard numerical
method compared against a weak baseline \citep{mcgreivy2024weak}. Recent comparisons at equal accuracy find that no
method dominates and that learned operators compete only at low or moderate accuracy~\citep{huang2026cost,zhang2026breakeven},
and that whether their training pays off depends on the problem~\citep{zhang2026breakeven}. These comparisons count the classical cost query by query; they trace
the gains of learned operators to hardware, skipped sequential steps and direct prediction of the output
\citep{huang2026cost}. A classical solver, however, often reuses work from one query to the next: a
factorization, a table of transmissions, the T-matrix of each object~\citep{waterman1965matrix}. We ask whether this reuse decides where learning
pays.

\begin{figure}[t]
  \centering
  \includegraphics[width=\linewidth]{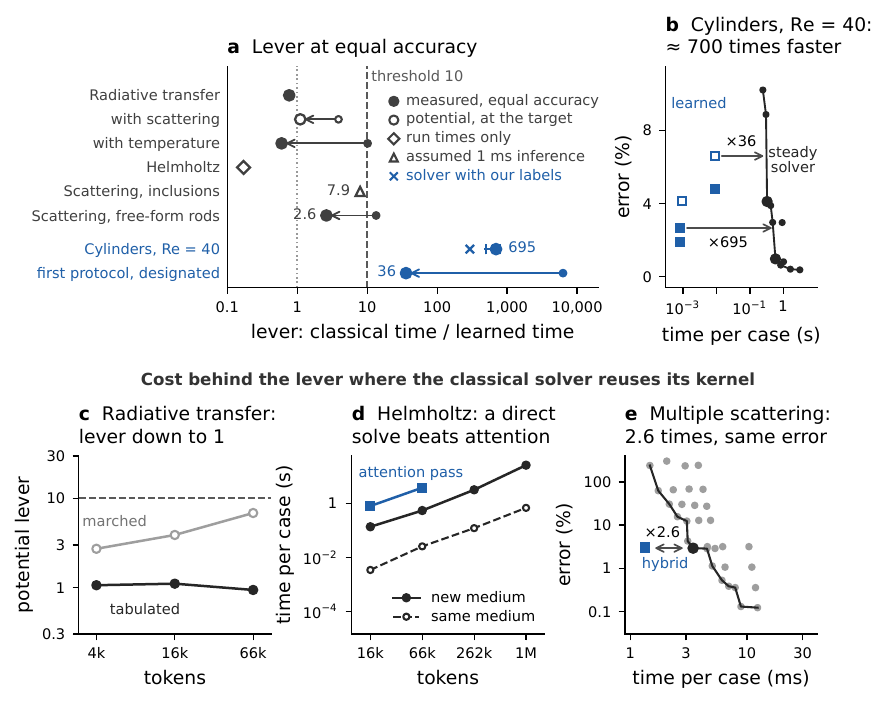}
  \caption{Learning pays where the classical solver recomputes a nonlinear flow (blue: a network trained on labels
  from a steady body-fitted solver is about 700 times faster than this solver, Section~\ref{sec:cylinders}), not where
  it reuses its kernel (grey: measured levers of at most 2.6, with one query per medium). (a)~Lever, the time of the cheapest classical setting at
  least as accurate as the learned model over the learned inference time, on a pinned CPU core; dashed: a lever of
  10. Filled circles: measured at equal accuracy; open circle: potential, the learned model credited with the target
accuracy; diamond: run times only, no model trained;
  triangle: an inference of 1~ms is assumed, no model trained. Bar at $\mathrm{Re} = 40$: 95\% interval over the
timings, 495 to 801; cross: 293, against a cheap solution corrected by a network trained on the same labels, about as
accurate. Arrows: before and after strengthening the classical solver,
  which divided three measured speed-ups by 5.1, 17 and about 70, and the potential lever with scattering by 3.5.
  The third speed-up is that of the model designated in our first protocol on the cylinders; its arrow also includes
  the change to steady references and to 40 groups (Appendix~\ref{app:cylinders}). The lever of radiative transfer without scattering is taken with tabulated
  optical depths (0.77; at most 0.2 with the closed-form depths of our test media, Section~\ref{sec:radiation}). (b)~Cylinders: errors on 40 groups against steady references, and times on three of these groups alternated in one session: the steady
  body-fitted solver (circles; line: settings that no cheaper setting beats; large: settings retained) and the learned
  models (filled squares: trained on steady labels, the network alone with 600 and 2,400 groups and, slower, the
  designated model; open squares: first protocol, time-marching labels), with the levers of the network alone and of
  the designated model of the first protocol.
  (c)~Radiative transfer, (d)~Helmholtz and (e)~multiple scattering: cost behind each lever
  (Sections~\ref{sec:radiation} to~\ref{sec:scattering}).}
  \label{fig:levers}
\end{figure}

We measure the lever, the time of the cheapest classical setting at least as accurate as the learned model divided by
the learned inference time. Both are timed on one pinned CPU core, under protocols frozen before each measurement
(Section~\ref{sec:protocol}). Before computing the lever, we strengthen every classical solver: we sweep its resolution, write
it in batches like the learned model, and replace its method where a faster one is known. Across three physics (radiation, waves and flow) and
seven cases (Table~\ref{tab:cases}), the levers fall on two sides (Figure~\ref{fig:levers}). Where the classical solver can
reuse its kernel, learned models are at best 2.6 times faster at equal accuracy with one query per medium, and often slower (in two of
these six cases, no model was trained); within the four problems
that we swept, the lever falls further with every query that shares the medium (Section~\ref{sec:reuse}). Where it
must recompute a nonlinear flow for each new
configuration, a learned model of groups of cylinders at $\mathrm{Re} = 40$, trained on labels from a steady
body-fitted finite-element solver, is about 700 times faster than this solver at equal accuracy. These flows also differ from the other cases by their
output, the mean drag of each body, and by their equations. We
therefore present reuse as a diagnostic to be read for a given workload, not as an established dividing line
(Section~\ref{sec:limits}). Strengthening our own baselines divided three earlier
speed-ups by 5.1 to about 70, at fixed references. Our contributions are:
\begin{itemize}
  \setlength{\itemsep}{1pt}
  \item a protocol for speed claims that reports the learning cost apart, with its breakeven count, and that separates levers
measured at equal accuracy from potential levers and
  from comparisons of run times (Section~\ref{sec:protocol}, Table~\ref{tab:cases});
  \item measurements, across kernels and before and after learning, of which compression each operator admits:
  attention compresses where the operator does (Section~\ref{sec:carry}, Appendix~\ref{app:compression});
  \item an account of what a learned model should carry: a decay law in the attention scores, started at the kernel's, keeps a
  learned hierarchy local and divides the error of a linear operator by 1.96, but a wake law degrades interacting
  wakes (Section~\ref{sec:carry});
  \item three refutable claims over seven cases (Section~\ref{sec:frontier}), and a sweep of reuse within four of them
(Section~\ref{sec:reuse});
  \item a test of the resulting rule on two unseen cases, which predicted the cost on both sides but not the learned
  accuracy: at $\mathrm{Re} = 100$, models trained on 200 groups missed the 10\% target. Trained on 1,600 groups
  labelled by an unsteady body-fitted solver, and started from a learned steady base, the network errs by 7.7\% on groups of 8 and is
  about 5,000 to 6,000 times faster than this solver at equal accuracy; without the base, it errs by 8.3\% and is about
  8,000 to 10,000 times faster (Section~\ref{sec:rule});
  \item a stronger competitor for these flows: cheap steady solutions corrected by a network trained on the same labels are about as accurate as our networks, at 300 to 600 times their cost (Sections~\ref{sec:cylinders} and~\ref{sec:rule}).
\end{itemize}

\section{Equal accuracy against strengthened solvers}
\label{sec:protocol}

When does a learned model beat a classical solver? We answer with one quantity: the speed-up at equal accuracy
against a classical solver that we first made as fast as we could, under rules fixed before each measurement
(Figure~\ref{fig:protocol}a, Appendix~\ref{app:protocol}).

\paragraph{Frozen protocols.}
Each comparison follows a written protocol, recorded before any measurement: the question and the predicted outcome,
the error metric and the reference it is measured against, the target accuracy, the thresholds that decide the
verdict, the held-out cases, the number of seeds, and what counts as cost. A script frozen with the protocol computes
the verdict from the raw outputs. A threshold changed afterwards stays beside the original as a dated amendment, and
the held-out cases are never used to tune either side. Where a held-out set had been examined before a protocol was
frozen, we drew new cases and report both (Appendix~\ref{app:cylinders}).

\paragraph{The lever.}
Let $\varepsilon_A$ be the error of the learned model on the held-out cases, measured against a reference of higher
fidelity, and $t_A$ its inference time per query. Each setting $s$ of the classical solver, such as a resolution, a
tolerance or a method, has an error $\varepsilon_C(s)$ on the same cases and a time $t_C(s)$. The classical frontier
\begin{equation}
  T_C(\varepsilon) = \min_s \,\{\, t_C(s) : \varepsilon_C(s) \le \varepsilon \,\}
  \label{eq:frontier}
\end{equation}
is the time of the cheapest setting at least as accurate as $\varepsilon$ among those that we timed, and the lever is
\begin{equation}
  L = T_C(\varepsilon_A) \, / \, t_A .
  \label{eq:lever}
\end{equation}
Learning pays where $L > 1$; our rule tests levers against a threshold of 10, fixed in advance
(Section~\ref{sec:rule}). The frontier is empirical, not a lower bound on classical run time: a setting or a method that we did not try could
lower it. For the
flows, we therefore quote each lever with its range under other settings, timings and test groups. When no learned
model reaches the target accuracy $\varepsilon^\star$ of the protocol, we
report the potential lever $T_C(\varepsilon^\star)/t_A$, which credits the model with this target. This number is
conditional: it says what a model with this inference time would gain if it reached
the target, against the settings that we tried. Table~\ref{tab:cases} says for each case whether the lever is measured
at equal accuracy, potential, or a comparison of run times alone; Figure~\ref{fig:levers}
gives each kind its own marker.

\paragraph{Strengthening the classical solver.}
A lever measured against a slow implementation measures the implementation. Before computing $L$, we therefore
strengthen each step of the classical solver and add every new setting to the frontier~\eqref{eq:frontier}
(Figure~\ref{fig:protocol}b). We sweep its resolution; we vectorize it over the objects of a query, as we do the learned model; and we replace its method where a faster one is known: tabulated transmissions for radiative transfer, a
sparse direct solve for Helmholtz, integral T-matrices coupled by Foldy--Lax~\citep{foldy1945multiple,lax1951multiple} for multiple scattering, warm starts, a Newton--Krylov solver and then body-fitted finite-element solvers, steady and unsteady, for the cylinders. Both sides are timed alone on one pinned CPU core, compilation excluded.

\paragraph{Set-up and workload.}
A query is one source in one medium, one array of scatterers or one group of bodies. The classical time includes what
a new object requires: mesh, tables, factorization or T-matrices (the T-matrices of the radial inclusions and the drag
of an
isolated cylinder, by which the forces are divided, are computed once for all queries and are not counted). Unless
stated otherwise, levers are given for one query per medium or per array, the workload with the least reuse.
Section~\ref{sec:reuse} varies the number of queries
per object, and charges the set-up of both sides.

\paragraph{Learning cost, reported apart.}
The lever compares inference alone. Generating the training data and training the model are reported apart, never
inside a threshold, with the number of queries that repays them against the strengthened frontier:
$N^\star = (C_{\mathrm{data}} + C_{\mathrm{train}})/(T_C(\varepsilon_A) - t_A)$, the breakeven count of
\citet{zhang2026breakeven}.

\section{What a learned model of long-range interactions should carry}
\label{sec:carry}

Among the attention models that we tested on kernel operators, the most accurate at equal cost is a hierarchical
attention shaped by the operator
(Figure~\ref{fig:reads}). We compared it with full attention and Transolver-style slices, not with recent low-rank
bottlenecks (Section~\ref{sec:limits}).
In pilots, it reaches 0.54 times the error of full attention on a fast-decaying kernel, and the same
error on a slowly decaying one, at 0.47 times the inference time of full attention; at equal cost, the hierarchical attention is 1.66 times more accurate than Transolver-style slices
(Appendix~\ref{app:compression}); the kernel's decay law then divides its error by 1.96, and a linear variant by a
further 3.8 with scattering. It still does not beat the classical solver with the same structure
(Section~\ref{sec:frontier}). Which part of the classical structure should such a model impose, and which should it learn?
Table~\ref{tab:ingredients} in Appendix~\ref{app:ingredients} compares each imposed ingredient against a control trained with the same data, budget and
seeds: imposing what the kernel guarantees helps; imposing a law that the flow does not follow hurts.

\paragraph{Attention compresses where the operator does.}
Where an interaction is an integral operator with an asymptotically smooth kernel, two well-separated groups of tokens
interact through a low-rank block, the structure that fast multipole methods and hierarchical matrices
exploit~\citep{greengard1987fast,hackbusch1999sparse,hackbusch2002introduction}; the rank grows with the frequency
for oscillatory kernels~\citep{rokhlin1990rapid,engquist2018approximate}; and convection-dominated problems can call
for clusters aligned with the flow~\citep{leborne2003hmatrices}. Without learning, a hierarchy of boxes needs up to seven times fewer entries per token than global anchors or a
window of neighbours. Only boxes aligned with the flow keep this gain for Oseen's wake. With learning, in pilots,
removing the farthest level of a learned hierarchy hurts a slowly decaying kernel and not a fast one. In the same pilots, a partition
aligned with Oseen's wake halves the error of square boxes at equal time (Appendix~\ref{app:compression}).
Hierarchical or global low-rank attention has been imposed before~\citep{zhu2021htransformer,liu2024hano,yang2026lrsa},
and the limit of hierarchical structure for oscillatory kernels anticipated~\citep{fan2019mnnh,liu2024hano}; to our
knowledge, which of these structures an operator admits had not been measured, before or after learning.
Classical fast methods exploit the same structure, so compression alone gives an attention-based learned model no edge
over them.

\paragraph{Architectures.}
On a grid of $N = n^2$ cells of side $h = 1/n$, each cell is a token. A quadtree groups the cells into boxes; a token
reads its near tokens one by one and, at each coarser level, one learned summary per far box of its interaction list,
as in the fast multipole method. A token therefore reads 82 entries at 1{,}024 tokens instead of 1{,}024. We call this model H1; it learns all its weights. On radiative transfer, H1 and its variants train
on 160 media with 20 sources each and are tested on 64 samples in 32 unseen media; the metric is the relative $L^2$ error of
the field. Appendix~\ref{app:models} gives the sizes, training and data of every model and the implementation of
every classical solver.

\begin{figure}[t]
  \centering
  \begin{minipage}[c]{0.52\linewidth}
    \includegraphics[width=\linewidth]{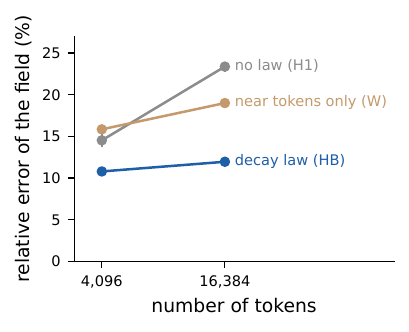}
  \end{minipage}\hfill
  \begin{minipage}[c]{0.45\linewidth}
    \caption{The decay law keeps a learned hierarchy accurate: relative error of the field, radiative transfer without
    scattering, two seeds per model, same data and budget; bars span the seeds. Without the law (H1), the near tokens
    keep 0.004 of the attention at 16,384 tokens, against 0.64 under the exact kernel; the model ends less
    accurate than the near tokens alone (W).}
    \label{fig:near}
  \end{minipage}
\end{figure}

\paragraph{Without the kernel's decay law, attention leaves the near tokens.}
\label{sec:res-bias}
H1 gives each far summary of level $l$ a learned bias started at $\ln 4^l$, the logarithm of the number of cells it
stands for. Its initial attention is then nearly uniform, and the 36 near tokens receive a share of order $36/N$ (0.003
at 16{,}384 tokens): to localize, training must open a logit gap of about $\ln(N/36)$, which grows with $N$. With
2{,}000 training steps, H1 partly localizes at 4{,}096 tokens (near mass 0.144) but not at 16{,}384. There its near mass
ends at 0.004 (0.64 for the exact kernel) and its error, 23.4\%, exceeds that of the near tokens alone, 19.0\%
(Fig.~\ref{fig:near}). In our radiative case the kernel is
$K_{ij} = h^2 e^{-\tau_{ij}} / (r_{ij}^2 + h^2/4)$, with $\tau_{ij}$ the optical depth along the segment; besides the attenuation $e^{-\tau_{ij}}$, it decays as
$r_{ij}^{-2}$. We add this decay law to every score:
\begin{equation}
  b_{ij} = -\frac{\beta}{2} \ln\!\left(r_{ij}^2 + \frac{h^2}{4}\right),
  \label{eq:bias}
\end{equation}
where $r_{ij}$ is the distance from token $i$ to near token $j$ or to the centre of far box $j$, and $\beta$ is learned
per head and layer from $\beta_0 = 2$, so that the factor $e^{b_{ij}}$ on each weight starts as the kernel's decay
$(r_{ij}^2 + h^2/4)^{-1}$. At a far box of level $l$, at a distance of order $2^l h$, the bias cancels
$\ln 4^l$ up to a constant, so that each entry starts with the kernel's weight times its number of cells. This model,
HB, keeps a near mass of 0.449 and errors of 10.8\% and 11.9\% at the two sizes: at 16{,}384 tokens it divides the
error of H1 by 1.96 (95\% interval 1.81 to 2.10, resampling the 32 test media) and takes 1.035 times as long at
inference.

\paragraph{The start must be local; the exact law matters less.}
Does this gain come from the kernel's law, or from any local start? Every start below uses the same model, data and
budget
(Table~\ref{tab:start} in Appendix~\ref{app:ingredients}). A power law steeper than the kernel's, $\beta_0 = 3$, keeps
the whole gain (11.7\%); a slower one, $\beta_0 = 1$, keeps
about half of it (18.1\%, with seeds at 15.6 and 20.6\%, an outcome that the frozen criterion leaves undecided); with
$\beta_0 = 0$, the bias is available but the start is that of H1, and nothing is gained (23.4\%). Training moves the
exponent, averaged over the heads of a layer, by at most 0.13: it does not find
the law by itself within this budget. One more start changes the law but not the locality: an exponential decay of the
distance, whose length gives the near tokens the same share of the attention as the kernel's law. It errs by 13.9\%,
1.16 times the error of HB (1.13 to 1.19 over the media), and keeps 83\% of the gain. A start as local thus does most
of the work, with either law, and the kernel's law keeps an edge. We therefore recommend a distance prior that starts
local, and the operator's own decay is a safe way to choose it. We did not test whether a longer training would let H1
become local.

\paragraph{Linearity in the source.}
\label{sec:res-linear}
With scattering, $G = Ke + \omega S G$, where $S = K/\rho(K)$ and $\rho(K)$ is the spectral radius of $K$, so that
$\omega$ is the multiplication factor of the medium; the response $G = (I - \omega S)^{-1} K e$ is linear in the source
$e$ for a fixed medium $\mu$. Our linear model, LIN,
splits HB into a medium path, which returns once per medium the attention weights $A_l(\mu)$ and a gain per channel
$g_l(\mu)$ of every layer, and a source path $w^{l+1} = w^l + [A_l(\mu)(w^l W_V^l) \odot g_l(\mu)] W_O^l$, started at
$w^0 = e\,a$ and read out as $G = w^L b$, with no bias, normalization or nonlinearity. The model is exactly linear in
$e$ (deviation below $10^{-7}$), and each further source costs the source path alone. At $\omega = 0.9$, LIN errs by 10.5\% against 39.5\% for HB, 3.8 times less (3.3 to 4.3 over the media), and is better on each of the 64
test samples, drawn in 32 unseen media.

\paragraph{A wake law in the scores hurts interacting wakes.}
An Oseen wake bias in the scores of the body tokens raises the error at 24 bodies from 10.4\% to 12.0\%, and from
10.7\% to 13.1\% with the cheap wake model of Appendix~\ref{app:cylinders} as input (models of our first protocol,
trained on time-marching labels). We read this as the
difference between a guarantee and an approximation: the decay of a linear kernel holds for every pair, whereas Oseen's
law linearizes the far wake, which the near wakes of shielded bodies do not follow. These bodies carry 89\% of the
squared error on groups of 16. The two cases suggest a design principle, which we do not test further:
impose what the kernel or the classical method guarantees (decay, linearity in the source, exact coupling), and learn
the rest.

\section{Learning pays on the flows, not where a kernel can be reused}
\label{sec:frontier}

The introduction makes three claims, each tested here against the measurement that would refute it. Where the
classical solver reuses its kernel, the lever stays below 10; a lever of 10 or more would refute this
(Sections~\ref{sec:radiation} to~\ref{sec:scattering}). Where it recomputes a nonlinear flow, the lever exceeds 10; a
classical setting at the learned accuracy less than 10 times slower than the learned model would refute this
(Section~\ref{sec:cylinders}). Strengthening the classical solver divided three earlier speed-ups, by 5.1, 17 and about 70, the last at fixed
references; one of them left unchanged would have refuted this. One other lever was left unchanged by the steady
solver: against references that were 3.7\% from the steady state when the learned model erred by 3.3\%, none of its
22 settings is as accurate. Against steady references the same solver lowers this lever
(Appendix~\ref{app:cylinders}).
Figure~\ref{fig:levers} gives the lever of every case and the cost behind it. Table~\ref{tab:cases} gives, for each
case, the output, the reference, the setting retained, what a query shares with the
next, and the level of evidence. Section~\ref{sec:reuse} then varies the reuse within a problem.

\begin{table}[t]
  \centering
  \footnotesize
  \setlength{\tabcolsep}{3pt}
  \renewcommand{\arraystretch}{1.08}
  \caption{Every case, by level of evidence: the seven cases of this section and the two unseen ones of Section~\ref{sec:rule} (cylinders at $\mathrm{Re} = 100$, Oseen flow). The error is the relative $L^2$ norm of the output (for the cylinders, of the drag ratios of the bodies of a group), averaged over the test cases; in parentheses,
  the errors of the learned model and of the classical setting. Reused: what the classical solver computes once and keeps for further queries on the same medium or on the same rods (Section~\ref{sec:reuse}); isolated drag: the drag of
  one isolated cylinder, by which the forces are divided, computed once for all queries and not counted. Times per
  query, set-up included, on one pinned CPU core, with one query per medium or per set of rods. Lever by Eq.~\eqref{eq:frontier}. $^{a}$~The classical side was strengthened after a first measurement (Sections~\ref{sec:radiation} and~\ref{sec:scattering}). $^{b}$~Protocol revised: new classical solver, labels, references and test groups; the results of the first protocol are in Tables~\ref{tab:steadyforty} to~\ref{tab:re100first}.
  $^{c}$~In parentheses, the lever with a classical time interpolated between the two settings that bracket the error of the model. A later session, on all the
  test groups, gives 662, 16,900 and 8,900 (Appendix~\ref{app:cylinders}). $^{d}$~On the fields $T^4$ of the case with temperature, two seeds.}
  \label{tab:cases}
  \begin{tabular}{@{}>{\raggedright\arraybackslash}p{2.35cm}>{\raggedright\arraybackslash}p{3.05cm}>{\raggedright\arraybackslash}p{3.0cm}>{\raggedright\arraybackslash}p{1.3cm}>{\raggedright\arraybackslash}p{1.45cm}>{\raggedright\arraybackslash}p{1.5cm}@{}}
    \toprule
    Case & Output (error), reference & Classical setting (error) & Reused & Classical, learned time & Lever \\
    \midrule
    \multicolumn{6}{@{}l}{\emph{Measured at equal accuracy}} \\
    \addlinespace[1pt]
    Radiative transfer$^{a}$ & field on $128^2$ tokens (11.9\%); exact kernel & tables along 8 directions, one product (2.0\%) & tables & 0.60~s, 0.79~s & 0.77 \\
    \quad with temperature$^{a}$ & temperature rise (18 to 20\%); solve with the exact operator & same tables, same fixed point & tables, spectral radius & 1.46~s, 2.4~s & 0.6 \\
    Free-form rods, $4 \times 4$$^{a}$ & far field (3.0\%); boundary integral, 96 nodes & T-matrices at 16 nodes, exact coupling (2.9\%) & T-matrices & 3.46~ms, 1.32~ms & 2.6 \\
    Cylinders, $\mathrm{Re} = 40$$^{b}$ & mean drag (2.7\%); converged steady solution & steady finite elements, second mesh, two Newton iterations (1.0\%) & isolated drag & 0.57~s, 0.82~ms & 695 (584)$^{c}$ \\
    Cylinders, $\mathrm{Re} = 100$$^{b}$ & mean drag (8.3\%); average over $t \in [50, 150]$ & unsteady finite elements to $t = 40$ (6.6\%) & isolated drag & 15.7~s, 1.5~ms & 10,300 (7,900)$^{c}$ \\
    \quad with a learned base$^{b}$ & same (7.7\%) & same (6.6\%) & isolated drag & 15.7~s, 2.6~ms & 6,000 (5,000)$^{c}$ \\
    \addlinespace[3pt]
    \multicolumn{6}{@{}l}{\emph{Potential: the learned model is credited with the target accuracy}} \\
    \addlinespace[1pt]
    Radiative transfer with scattering$^{a}$ & field of positive sources (9.2 to 9.7\%$^{d}$, target 10\%); exact operator & same tables, conjugate gradients (below 10\%) & tables, spectral radius & 1.20~s, 1.09~s & 1.1 \\
    \quad signed sources$^{a}$ & same (10.5\%, target 10\%) & same & tables & 0.68~s, 1.09~s & 0.6 \\
    Oseen flow, $\mathrm{Re} = 0.1$ & drag (targets 1 and 10\%); fundamental solutions, 32 sources per body & same method, 4 sources per body & kernel in closed form & Section~\ref{sec:rule} & 0.02 to 5.2 \\
    \addlinespace[3pt]
    \multicolumn{6}{@{}l}{\emph{Run times only: no model trained}} \\
    \addlinespace[1pt]
    Helmholtz & field on $128^2$ unknowns; residual of the discrete system & sparse direct solve & factors & 0.142~s, 0.832~s & 0.17 \\
    \addlinespace[3pt]
    \multicolumn{6}{@{}l}{\emph{Hypothetical inference time: no model trained}} \\
    \addlinespace[1pt]
    Radial inclusions, 16 & field; extrapolated fine grids & tabulated T-matrices, exact coupling & T-matrices & 7.9~ms, 1~ms assumed & 7.9 \\
    \bottomrule
  \end{tabular}
\end{table}

\subsection{Radiative transfer: tabulated transmissions erase the speed-up}
\label{sec:radiation}

Can a learned model beat a classical solver that computes its transmissions once per medium? Without scattering, a
quadrature on the partition of H1, with the optical depths of the test media in closed form, reaches the error of HB
(11.9\% at 16{,}384 tokens) in at most 0.165~s, against 0.840~s for HB: the lever is at most 0.2; in the time of HB
the quadrature errs by 0.18\%. These depths are known in closed form only for our test media, an advantage the learned model does not have. For
a general medium, known like the input of HB through its opacity at the tokens, the depths must be computed. Marched
on the grid, they make the quadrature slower than HB (4.08~s for an error of 1.95\%; Appendix~\ref{app:models}).
Tabulated along 8 directions, as with scattering below, they do not: a query, the tables and weights of one medium
then one product, takes 0.60~s for an error of 1.96\%, against 0.79~s for HB timed in the same session. The lever is
0.77: without a closed form, the learned model is still slower, and six times less accurate.

With scattering ($\omega = 0.9$, positive fields, one query per medium), the classical solver iterates on
$I - \omega S$; we report the potential lever at the 10\% target. With transmissions marched on the grid it was 2.7,
3.9 and 6.9 at 4{,}096, 16{,}384 and 65{,}536 tokens (the last a proxy), and it grew with $N$. Tabulating the optical
depths along 8 directions, at an operator error of $7.2 \times 10^{-4}$, brings it to 1.06, 1.10 and 0.94
(Figure~\ref{fig:levers}c): the tables cost 0.62~s per medium at 16{,}384 tokens, against 3.7~s for marching; the spectral radius of the
quadrature, estimated once per medium, costs 44 products, 0.54~s; each iteration then costs one product.

The outcome holds inside a nonlinear solve. We embed LIN in a radiation and temperature balance with losses, in which
all methods share one Anderson-accelerated fixed point and only the radiative operator changes
(Appendix~\ref{app:coupled}). LIN, trained on signed sources, keeps its accuracy on the positive fields $T^4$ (operator
error 9.2\% and 9.7\% for two seeds); the hybrid converges in about 11 applications, to an error of 18 to 20\% of the
temperature rise. The classical solver with tabulated transmissions reaches this accuracy in 0.60 and 0.61 times the
hybrid's time, and its floor is 1.0\% of the rise. The solve is nonlinear, yet its radiative kernel is reused:
nonlinearity alone does not make learning pay. The pilot of this comparison had found a lever of 10.1; three
corrections of the classical solver divided it by 17: a scattering solve consistent with the quadrature's own spectral
radius (operator error on $T^4$ from 14.9\% to 1.7\%), the measured cost of a product in place of an upper bound, and
tabulated transmissions.

\subsection{Helmholtz: a sparse direct solve beats attention}
\label{sec:helmholtz}

Can a learned model beat a classical solver that factorizes the operator once per medium? For the 2D Helmholtz
equation in a variable medium (five-point stencil, 15 points per vacuum wavelength, absorbing layer), a sparse direct
solve is exact to a relative residual of $1.1 \times 10^{-13}$. For a new medium it costs 0.17 and 0.14 times one pass
of our hierarchical attention at 16,384 and 65,536 unknowns (0.142~s against 0.832~s, and 0.566~s against 3.97~s;
Figure~\ref{fig:levers}d). When the medium repeats, the solve costs 0.004 and 0.007 times an attention pass. These are run times only: the residual certifies the solution of the discrete system, not the accuracy of the field in
the continuum, and we trained no model here. On this grid, a learned model that cost one
attention pass would lose even if it were exact: the factorization is paid once per medium and attention pays its whole pass for every query; with growth
exponents of 1.26 and 1.13, the two costs would cross only near $2.3 \times 10^{10}$ unknowns.

\subsection{Multiple scattering: T-matrices leave at most a 2.6 times speed-up}
\label{sec:scattering}

Does learning pay when each obstacle's response can be computed once and reused? Multiple scattering couples the
T-matrices of the obstacles (Foldy--Lax). With radially symmetric inclusions the responses are tabulated, and the coupling of 16 inclusions costs 7.9~ms. A model that answered in 1~ms would have a lever of 7.9; we trained none,
and this number is hypothetical.
With arbitrary shapes, here voids in a composite probed by shear ultrasonic waves and arrays of free-form dielectric
rods, each new shape needs a boundary integral.
Models that learn the whole problem from tokens failed: trained on 600 configurations, they erred by 70 to 91\% on new
groups of 16 obstacles, since the resonant response of each object was not represented finely enough (an isolated rod
to about 21\%) and the errors compounded in the coupling. Learning only the T-matrix of each rod, with a dense network trained
on 20{,}000 shapes, exact coupling and far field, gives 3.0\% error on 40 new $4 \times 4$ arrays in 1.32~ms (0.23~ms learned); the classical solver errs by 2.92\% in 3.46~ms (Foldy--Lax at order 4,
16-node T-matrices): a lever of 2.6 (Figure~\ref{fig:levers}e). The lever was 13.4 in a pilot whose classical side solved a boundary integral
and whose two methods were written object by object; Foldy--Lax at equal accuracy gave 5.1. The coupling, shared by both methods, takes 1.10~ms, so even a free network would leave at
most 3.1.

\subsection{Cylinders at $\mathrm{Re} = 40$: about 700 times faster than a steady body-fitted solver}
\label{sec:cylinders}

Does learning pay when the solver must recompute a nonlinear flow for every new configuration? We predict the forces
on each cylinder of a group of circular cylinders at $\mathrm{Re} = 40$, where an isolated cylinder has a steady wake,
as interaction ratios: the drag and lift of each body divided by the drag of an isolated cylinder in the same box. The
classical solver discretizes the steady equations by finite elements on a mesh fitted to the cylinders, with a third-party
code (NGSolve~\citep{schoberl2014ngsolve}, checked on the benchmark of \citet{schafer1996benchmark};
Appendix~\ref{app:cylinders}). A setting is a mesh size and a number of Newton iterations. The references are
converged solutions with cubic elements, from which a coarser level differs by 0.08\% on the six test groups where
we computed it. The error of a group is the
relative $L^2$ norm of its drag ratios, averaged over the test groups.

The learned model is a transformer with one token per body, which sees the geometry only through the relative
displacements of each pair (Appendix~\ref{app:models}). It is trained on 400 groups of 2 to 8 bodies and 200 of 9 to
16, labelled by the steady solver at a setting within 0.3\% of a finer one on 16 training groups (0.5\% at most), in
1.5~s per group; the
predictions of three seeds are averaged. On 40 groups of 8 bodies drawn after the protocol was frozen, this model
errs by 2.7\% (5.2\% at most), in 0.82~ms per group.

\paragraph{Lever.}
On the same 40 groups, the steady solver errs by 3.0\% on its coarsest mesh with two Newton iterations, in 0.47~s
per group with the meshing; by 1.0\% on the next mesh, in 0.57~s; and by 0.4\% at the setting of the labels, in 1.6~s
(Figure~\ref{fig:levers}b, Table~\ref{tab:steadyforty}). Each of these times, like that of the model, is the median
of nine measurements, three rounds over three of the groups, alternated in one session. The cheapest setting at least as
accurate as the model is the second one: the lever is 695.

How well is this number known? The nine timings of the model, whose median is 0.82~ms, range from 0.7 to 2.2~ms:
resampling the nine paired timings gives a 95\% interval of 495 to 801 for the lever. The network of the same architecture
trained on the other labels, timed at 0.92~ms in the same session, would give 617. The lever also moves in steps with
the settings we timed: the coarsest mesh misses the accuracy of the model by 0.3 points and would give 573, the setting
of the labels would give 1,900, and a classical time interpolated between the two settings that bracket the error of
the model, as in Section~\ref{sec:rule}, would give 584. Over 10,000 paired resamples of the 40 groups, the second setting is
retained 98\% of the time. A later session, on another virtual machine, timed the same queries twice on each of the 40
groups, under a protocol frozen after these results
(Appendix~\ref{app:cylinders}). The lever is 662 (642 to 683 when the groups are resampled), and the solver takes 0.62
to 0.86~s depending on the group. The mean could also hide the worst groups. If the solver must match the network on
the 90th percentile of the errors, on the worst group or on the shielded bodies, the coarsest mesh is enough and the
lever is
573 (Table~\ref{tab:measures}).

\paragraph{Against a solver helped by the same labels.}
The steady solver takes nothing from the 600 labelled groups. A stronger competitor, no longer purely classical,
would: a cheaper solution, corrected by a model fitted on these labels (Table~\ref{tab:assisted} in
Appendix~\ref{app:cylinders}).
The coarsest solution, without any Newton iteration, errs by 10.2\% in 0.24~s. Four fitted coefficients bring it to
8.0\%. A network with the architecture and the training of ours, fed with this solution, reaches 2.9\%: this hybrid
pays for a solver and is no
more accurate than the network alone, which errs by 2.7\%. The lever of Eq.~\eqref{eq:frontier} thus stays at 695;
with the hybrid taken as equivalent, it would be 293.

\paragraph{Learning cost and more data.}
The 600 labels take 894~s on one core and each training 387~s: against the steady solver at equal accuracy, the
labels and three trainings are repaid after about 3,600 queries. With 2,400 groups labelled in the same way, the
error falls to 1.9\% (3.2\% at most); the same classical setting is retained, so the lever stays at 695, and the
breakeven count rises to about 8,300. On larger groups the model is less accurate: against steady solutions on a
finer mesh, it errs by 4.6\% on 20 groups of 16 bodies (3.0\% with 2,400 training groups) and by 7.6\% on 10 groups
of 24, outside the training range (5.1\%). These are the test groups of the first protocol, and their steady solutions
were not checked against a finer level.

\paragraph{What steady labels change.}
Our first protocol labelled the same 600 groups with a time-marching solver: Brinkman penalization at 12 points per
diameter, started from rest, with the forces averaged over 20 to 30 convective times. A label took 54.7~s for a
group of 8 and 57.3~s for 16, against 1.45 and 2.25~s for a steady one of the same size: 38 and 25 times more, the
two solvers being timed in different sessions. These labels sit 3.0\% from the steady ones on average, from 1.0\% for 2 bodies to 4.5\% for 16.
Trained on them with the same settings, the same network errs by 4.1\% on the 40 groups, against 2.7\%: a ratio of
0.64 (95\% interval 0.57 to 0.73), under a criterion frozen before the measurement. Where does the gain come from? On
six groups for which both kinds of reference exist, the first network errs by 4.2\% against the steady references:
2.7\% along the bias of its labels, and a remainder of 3.1\% (Appendix~\ref{app:cylinders}). For the network trained
on steady labels the aligned part is $-0.8\%$ and the remainder 3.0\% (1.5\% to 4.9\% over the groups). On these six
groups, where the ratio of the two errors is 0.78, the first network had learned the bias of its labels, and the
mean remainder did not move (group by group it changes by $-0.9$ to $+1.7$ points).

\paragraph{First protocol.}
The model designated before our first test adds to this network an Oseen wake bias in the attention scores and a cheap
model (a coupled superposition of wake deficits) given as input and used as a base (Appendix~\ref{app:cylinders}).
With time-marching labels, it was 6,300 times faster than the label setting, 446 times faster than the cheapest
setting of the time-marching solver at least as accurate, and 47 times faster than the steady solver on six groups;
on the 40 groups it errs by 6.6\% and its lever is 36. From the label setting to the steady solver on the 40 groups,
the speed-up of this model has thus been divided by more than 100: by 73 to 90 at fixed references, the rest coming
with the steady references and the larger test set (Appendix~\ref{app:cylinders}). Retrained on
steady labels, the designated model errs by 4.8\%, for a lever of 36 and a breakeven count of about 4,200. Its
inference takes 9.0~ms, most of it in the cheap model when we measured the two apart (8.4 of 8.7~ms in the first
protocol). It is less accurate than the network alone under either convention: 4.8\% against 3.3\% seed by seed,
3.7\% against 2.7\% with three seeds averaged. The network alone is therefore the model we report: the first test had shown it faster and more accurate than
the designated model, and the protocol of this section, frozen before the 40 groups were drawn, names it as its
principal arm. Appendix~\ref{app:cylinders} gives the designated model, the six groups and the time-marching
baselines.

\paragraph{Limits.}
References and labels are solutions of the steady equations: they give the long-time flow only where this flow is
steady. We
checked two dense groups of 8 bodies. Marched to 90 convective times, their lift still oscillated with a slowly
decaying amplitude, and their late force averages are within 2.6\% and 3.9\% of the steady solutions
(Appendix~\ref{app:cylinders}). Larger groups were not checked, and the smooth growth of the gap between the two kinds
of labels with the number of bodies does not settle the question. The box may confine the densest groups (enlarging
it from 24 to 36 diameters changed their drag ratios by 5.7\%); both sides share this box, so the ratios are those of
a confined flow. The network was trained with one setting, without tuning, and we did not test a GPU implementation
of either side.

\subsection{Within one problem, each reuse lowers the lever}
\label{sec:reuse}

The cases above differ by more than reuse: equations, outputs and solvers change as well. What does reuse do when the rest is fixed? In
four problems where the classical solver keeps part of its work, we hold the operator, the output, the reference and both methods, and vary the
number $m$ of queries that share an object: sources in one medium, or arrays built from the same 16 rods. Each side pays its set-up $P$ once and
its application $Q$ at every query, so that $L(m) = (P_C + m\,Q_C)/(P_A + m\,Q_A)$, at the times measured in the session of that case; the cheapest
classical setting is chosen again for each $m$. The classical set-up is the tables of transmissions, the
factorization or the T-matrices; with scattering and positive fields, the estimate of the spectral radius of the quadrature adds about as much as the tables. The learned set-up is the medium path of LIN with scattering, and the learned T-matrices for the rods; HB and the
attention pass timed for Helmholtz reuse nothing from one source to the next. This sweep reads archived times, after the verdicts and without a frozen criterion.

\begin{figure}[t]
  \centering
  \begin{minipage}[c]{0.5\linewidth}
    \includegraphics[width=\linewidth]{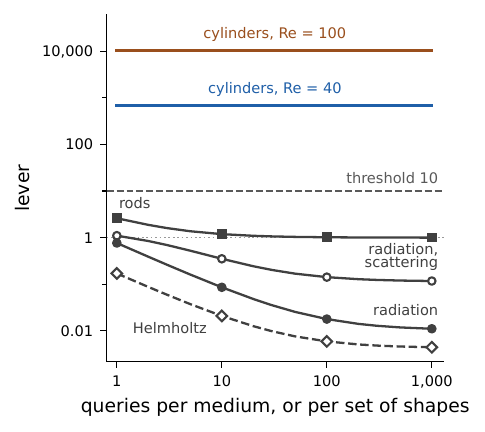}
  \end{minipage}\hfill
  \begin{minipage}[c]{0.46\linewidth}
    \caption{Within one problem, the lever falls as more queries share what the classical solver computes once: sources per medium, or arrays per
    set of 16 rods. Set-up and application are charged on both sides, from times measured on one pinned CPU core in the session of each case. Filled markers: measured at
    equal accuracy; open circles: potential, at the 10\% target (positive fields, $\omega = 0.9$); diamonds: run times only. Radiation and Helmholtz: 16,384 tokens. The levers of the
    cylinders do not depend on this number: from one group to the next, the retained solvers keep only the drag of an isolated cylinder (network alone at both Reynolds numbers).}
    \label{fig:reuse}
  \end{minipage}
\end{figure}

The lever falls with every added query (Figure~\ref{fig:reuse}). With 10, then 100 sources per medium, it goes from 0.77 to 0.09 and 0.02
in radiative transfer, and from 0.17 to 0.02 and 0.006 for Helmholtz. With scattering, the potential lever goes from 1.1 to 0.35 and 0.14 (from 0.62 to
0.27 and 0.17 with signed sources): from the second source on, the classical solver is the faster of the two. For the rods, whose coupling is
common to both sides, the lever goes from 2.6 to 1.2 and 1.0. The breakeven count follows the workload: the labels and the training of one
network of T-matrices, 133~s, are repaid after about 63,000 arrays if each brings new shapes, and after ten times more if ten arrays share
theirs. Below a lever of 1, learning is never repaid.

Reuse is thus a mechanism that acts within a problem, and not only a property that sorts our problems. It is not, however, what puts these
problems below our threshold of 10. With one query per medium, where nothing is shared between queries, no lever exceeds 2.6, because the
classical set-up itself is cheap: 0.17 to 1.8 times the time of a learned query. On the flow side, all the cylinders are
identical, yet the retained solvers keep from one group for the next only the drag of an isolated cylinder, computed once for all queries: their levers do not depend on $m$.

\section{The rule predicts cost, not learned accuracy}
\label{sec:rule}

The cases of Section~\ref{sec:frontier} suggest a rule: learning a long-range operator pays where the classical solver
must recompute a nonlinear flow for each query, and not where it can reuse its kernel. We tested it on two unmeasured
cases, with predictions frozen before any computation: groups of cylinders at $\mathrm{Re} = 100$, whose wakes shed
vortices, should give a lever above 10; groups in Oseen flow at $\mathrm{Re} = 0.1$, whose fundamental solution is
known, a lever below 10 (two-dimensional Stokes flow has no solution in an unbounded domain).

\begin{figure}[t]
  \centering
  \includegraphics[width=\linewidth]{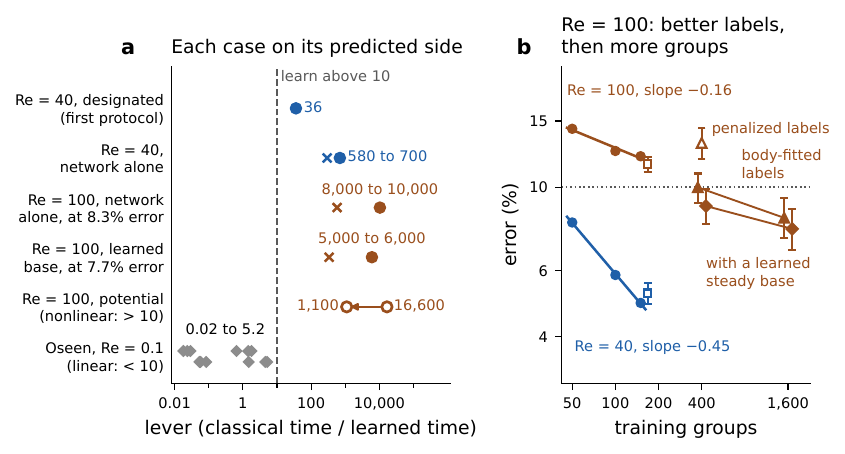}
  \caption{The rule tested on two unseen cases. (a)~Levers on a pinned CPU core against the rule's frozen threshold of
  10 (dashed). Oseen flow at $\mathrm{Re} = 0.1$, predicted below 10: twelve levers between 0.02 and 5.2 (two learned
  models credited with targets of 1\% and 10\%, groups of 8 to 24 bodies). Cylinders at $\mathrm{Re} = 100$, predicted
  above 10. Open circles and arrow: potential lever at the 10\% target, about 16,600 against our penalized solver, then
  1,100 against the body-fitted one. Filled: levers measured against the settings of the body-fitted solver fixed in
  advance, for the network alone (8.3\% error) and with a learned steady base (7.7\%), both trained on 1,600
  groups. $\mathrm{Re} = 40$ for reference, against a steady body-fitted solver on 40 groups: the network alone, and
the model designated in our first protocol (36). Markers: Eq.~\eqref{eq:frontier}, 695,
  10,300 and 6,000; labels: the range down to the lever with an interpolated classical time; crosses: 293, 576 and
336, against a cheap solution corrected by a network trained on the same labels, about as accurate
(Table~\ref{tab:assisted}).
  (b)~Circles: validation error of the same network, one seed, against the number of training groups, with power-law
  fits; squares: three seeds at 150 groups. Triangles: at $\mathrm{Re} = 100$, error on 40 fresh groups against
  converged references, three seeds averaged, with 95\% intervals: network alone with penalized labels (open) and with
  body-fitted labels (filled); diamonds: with the learned steady base. Dotted: the 10\% target.}
  \label{fig:rule}
\end{figure}

\paragraph{Cost: the prediction holds on both sides (Figure~\ref{fig:rule}a).}
At $\mathrm{Re} = 100$, the cheapest classical setting with a mean drag error below 10\% on the 40 groups of 8 of the
test below (8.1\%; 12 points per diameter, forces averaged over $t \in [30, 60]$) takes 144.5~s on one CPU core:
against the 8.7~ms of the designated model of Section~\ref{sec:cylinders}, the potential lever is about 16,600
(24,956 in the pilot, on four groups against its own reference; Appendix~\ref{app:models}). The body-fitted solver
introduced below reaches the target in 11.8~s: at equal machine speed, this lever falls to about 1,100, still on the
predicted side. In Oseen flow, the method of fundamental
solutions converges spectrally: an error of 1\% costs 0.47~ms for 8 bodies and 4.45~ms for 24; crediting the network
alone and the designated model with the target accuracy, the twelve levers lie between 0.02 and 5.2
(Figure~\ref{fig:rule}a).

\paragraph{Accuracy: with 200 training groups, the learned models miss the target.}
The network alone and the designated model of Section~\ref{sec:cylinders} were retrained without retuning on 200
groups of 2 to 8 cylinders and tested on 40 new groups of 8, against references of our penalized solver at 16 points
per diameter. They err by 14.7\% and 17.8\% (median of three seeds; the cheap model alone, 37.0\%), against 10.5\% in 33.9~s for the
cheapest classical setting of the test. The models are 3,671 to 127,667 times
cheaper per query than this more accurate setting, which bounds their levers from above; they miss the 10\% target,
so only the potential lever counts (Section~\ref{sec:protocol}). At this data budget the positive
side of the rule is not confirmed.

\paragraph{Why: the classical cost and the difficulty grow together.}
Four pilots on the same simulations locate the difficulty. The validation error of a single network falls as $n^{-0.16}$ with the number $n$
of groups, so 10\% would take it about 2,300 groups, 62~h of simulation on two cores. Shorter training, weight decay and a
narrower network stay within the seed-to-seed spread. Sums of learned pair contributions err by 13.8\% to 15.0\%,
against 11.5\% for the network alone: the interaction at $\mathrm{Re} = 100$ is not a sum of pairs. At equal data, the
same network is twice as accurate at $\mathrm{Re} = 40$ (5.2\% against 11.5\% with 150 groups); its error decays with an
exponent of 0.45 in the number of training groups, against 0.16 (seed 0;
Figure~\ref{fig:rule}b); part of the gap comes from weaker interactions at
$\mathrm{Re} = 40$ (error normalized by that of a model without interaction: 0.17 against 0.28).

\paragraph{Our labels and references were not accurate enough.}
With 400 training groups and the predictions of three seeds averaged, the network alone errs by 11.1\% on 40 fresh
groups (test~C), still above the target (Appendix~\ref{app:cylinders}, Table~\ref{tab:re100first}). Up to this point our
penalized solver had supplied the labels, the references and the classical times. We therefore built an unsteady
finite-element solver on meshes fitted to the cylinders, with the third-party code of Section~\ref{sec:cylinders}. Its
forces, averaged over $t \in [50, 150]$, about 17 shedding cycles of an isolated cylinder, become the references: on
eight groups, a finer level differs by 1.2\% on average and 2.4\% at most, and on eight others a second code, written for
this check, by 1.5\% and 3.1\% (Appendix~\ref{app:cylinders}). Against them, on the same 40 groups, our
references at 16 points per diameter err by 6.9\% and our labels at 12 points by 10.6\%. The network errs by 12.2\%
over 120 groups: test~C, the fresh groups of the next paragraph and 40 others, drawn to compare the solvers. The
classical side also becomes much cheaper. On the fresh groups, marching the body-fitted solver to $t = 30$ gives an error of 8.4\% in 11.8~s. A steady solution with one adjusted viscosity needs
no march: it errs by 12.8\% in 0.87~s. The network errs by 13.1\% on these groups, so its lever falls to 575; over the
120 groups it is 4,400, against 29,900 with our own solver and references.

\paragraph{Better labels, then more groups: the target is met.}
A $2 \times 2$ design, frozen before any new label was computed, crosses the number of training groups, 400 or 1,600,
with a learned steady base. The labels come from the body-fitted solver, at a setting 5.4\% from the references, in
12~s per group. The base is itself a network, trained on steady solutions of 4,000 groups at one effective Reynolds
number chosen on training groups. Its prediction is the input and the starting point of the network that learns the
labels. Feeding a network trained on cheap data to one trained on accurate data is the principle of multi-fidelity
networks~\citep{meng2020composite}. No solver runs at inference. The test uses 40 fresh
groups of 8 bodies (Table~\ref{tab:re100}, Figure~\ref{fig:rule}b). The model designated in advance, with the base and
1,600 groups, errs by 7.7\% (97.5\% interval 6.7 to 8.9\%) in 2.6~ms. Without the base, the network errs by 8.3\% (7.2
to 9.5\%) in 1.5~ms; it was not the designated model, but it would pass the same criteria.

We compare both with 101 classical settings, which include the steady solution and its average with each march. For
either model, the cheapest setting at least as accurate takes 15.7~s: the levers are 6,000 and 10,300. Resampling the
groups gives 4,500 to 6,000 and 7,800 to 10,300; resampling the nine timings gives 5,400 to 7,300 and 9,500 to 13,900.
Timed whole on each of the 40 groups in a later session, on another virtual machine, the same queries give higher
levers, 8,900 and 16,900
(Appendix~\ref{app:cylinders}). An interval drawn from one session thus does not cover the change of machine; we keep
the lower values. The
levers also depend on the five averaging windows fixed in advance. A classical time interpolated between the two
settings that bracket the learned error gives 5,000 and 7,900; windows refined on two other test sets, for the same
marches, give 5,200 and 8,900 (Appendix~\ref{app:cylinders}). We therefore quote 5,000 to 6,000 and 8,000 to 10,000. The
labels and the training take 7.3 core-hours with the base and 5.6 without; they are repaid after about 1,700 and 1,300
queries (20 more with the base if the choice of its effective Reynolds number is counted).

\paragraph{The largest gain comes from the labels.}
With the same 400 groups, the same network errs by 13.1\% when trained on our labels and by 10.0\% on those of the
body-fitted solver: a ratio of 0.76 (95\% interval 0.69 to 0.85), after 0.64 at $\mathrm{Re} = 40$
(Section~\ref{sec:cylinders}). The first of these networks carried the errors of its labels: on test~C, its error has a
component of 6.5 points along their bias, against $-1.2$ points with the new labels (Appendix~\ref{app:cylinders}). Four
times more groups multiply the error by 0.83 (0.74 to 0.92). The learned base
multiplies it by 0.89 (0.80 to 0.99) with 400 groups and by 0.93 (0.83 to 1.04) with 1,600. The designated model thus
errs 6.6\% less than the better of its two ingredients taken alone. This is short of the 8\% fixed in advance, and the
97.5\% interval, $-6$ to 17\%, leaves the benefit of the combination undecided. The base had looked complementary
because of our labels. Over the 120 groups, the error of the network trained on them is almost unrelated to that of the
steady solution (cosine 0.08); with the new labels the two errors partly align (0.48 with 400 groups, 0.54 with 1,600).
What
remains sits in the shielded bodies: the root-mean-square error of the designated model is 0.09 for them and 0.04 for
exposed bodies, in units of the drag of an isolated
cylinder.

\paragraph{Do the averages hide something?}
With either network, five or six of the 40 groups err by more than 12\%, and the worst group by 21.4\% without the
base and 17.4\% with it. We therefore asked the solver to match the networks on other measures than the mean error
(Table~\ref{tab:measures}). On the 90th percentile and on the ten worst groups, it needs the same march, and the
levers do not change. On the median, they fall to 4,500 with the base and 7,800 without; on the shielded bodies, to
7,800 for the
network alone. The single worst group brings the lever of the network alone down to 2,000. Which of the two networks
is the better one, 40 groups do not tell. With the base, the error is lower by 0.5 points on average (95\% interval
$-0.3$ to 1.4), and on 21 groups out of
40. The averaging window of the references is not the reason. Its two halves give drag ratios that differ by 2.6\% on
average over 120 groups, where a finer mesh and time step move them by 1.2\% on eight groups. Yet over each half and
each quarter of $[50, 150]$, the gap
between the two networks stays between 0.4 and 0.8 points, and its interval always contains zero.

\paragraph{Against a solver helped by the same labels.}
At this Reynolds number, the classical time is that of an unsteady march, which a hybrid avoids. The steady solution
with one adjusted viscosity errs by 12.8\% in 0.87~s. Four coefficients fitted on the training labels bring it to
11.1\%, and the
network of the designated model, fed with it in place of the learned base, to 7.8\%. Against this hybrid, the lever of
the network alone falls from 10,300 to 576. The designated model is ahead of it by less than 0.1 point on these groups
and behind it over the 120 groups of Appendix~\ref{app:cylinders} (7.7\% against 7.5\%); its lever against the hybrid
would be 336. The levers of 5,000 and more thus hold against solvers that learn nothing from the labels. Against one
that does, running no solver at all still divides the time by about 300 to 600.

\begin{figure}[t]
  \centering
  \includegraphics[width=\linewidth]{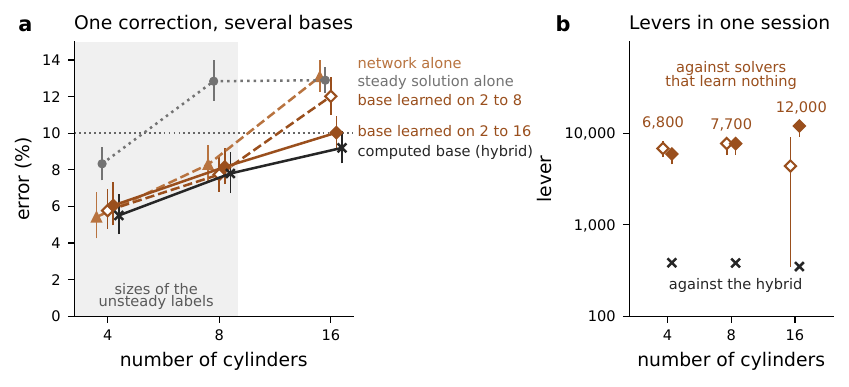}
  \caption{Other group sizes at $\mathrm{Re} = 100$, with no network retrained: 30 groups of 4 cylinders, half as dense as the others, the 40 fresh groups of 8 and 30 groups of 16.
  (a)~Mean drag error, with 95\% intervals over the groups. The three models with a base share one correction, learned on 2 to 8 cylinders; their base is learned on
  2 to 8 (the designated model, open diamonds), learned on 2 to 16 (filled diamonds) or computed by the steady solver (crosses). Shaded: sizes of the unsteady labels; dotted: the 10\% target.
  (b)~Levers on a pinned CPU core, the three sizes timed in one session. Diamonds: Eq.~\eqref{eq:frontier} for the two models with a learned base, against the settings that learn nothing, with 95\% intervals over the groups.
  At 16, the interval of the designated model reaches down to the time of the steady solution alone, accurate enough in some resamples. Crosses: the base of 2 to 16, with the hybrid among the
  settings. Points are shifted sideways for legibility.}
  \label{fig:sizes}
\end{figure}

\paragraph{Other group sizes: the learned base fails first.}
So far, every test group at $\mathrm{Re} = 100$ has 8 cylinders. We tested the same networks, retraining none, on 30
fresh groups of 4 and 30 of 16, twice the largest size of the unsteady labels, under a protocol frozen before any
computation on them (Figure~\ref{fig:sizes}, Appendix~\ref{app:cylinders}). At 4, the designated model errs by 5.8\%
and its lever is 6,000 to 6,800, the lower value with an interpolated classical time; at 8, it is 6,400 to 7,700 in
the same session. On groups of 4, the steady solution alone already meets the target (8.3\% in 0.37~s): there, the
lever holds at the accuracy of the network, not at the target. At 16, the designated model errs by 12.0\% and the
network alone by 13.1\%. Neither is measurably more accurate than the steady solution alone (12.9\%), and their levers
fall to 4,400 (95\% interval 350 to 9,200) and 660.

The loss comes first from the learned base. It is 2.2\% from the computed steady solution at 8 and 7.2\% at 16; with
the computed solution in its place, the same correction errs by 9.2\% at 16, after 7.8\% at 8. Extending the base
takes only steady labels, 2.25~s for a group of 16 against 27.9~s for an unsteady label (timed in different sessions).
At its effective Reynolds number of 40, the base solves the problem of Section~\ref{sec:cylinders}, for which a
network was trained on 2,400 groups of 2 to 16 cylinders. Used as the base, this network brings the error at 16 to
10.0\% (95\% interval 9.1 to 11.0\%), just above the target, for a lever of about 9,000 to 12,000, still without a
solver at inference. The error stays 9\% above that with the computed base (98.75\% interval 2 to 16\%): our frozen
margin of 15\% leaves this comparison undecided. With the hybrid described above among the settings, the levers of the
models with a learned base are 349 to 385 at the three sizes, if we neglect the lead of the designated model at 8,
less than 0.1 point.

\paragraph{What the test tells.}
The rule predicts where learning could pay. Credited with the 10\% target, the designated model of
Section~\ref{sec:cylinders} would collect a lever of at most 33 at $\mathrm{Re} = 40$, where a steady solver applies,
and about 1,100 at $\mathrm{Re} = 100$ on groups of 8, where a solver that learns nothing must march an unsteady flow in time. The rule does not predict
whether the learned model reaches the accuracy needed to collect this lever. At $\mathrm{Re} = 100$ the first models
missed it; on the fresh groups of 8, the two models whose 97.5\% interval stays clear of 10\% learned the labels of another
solver on 1,600 groups, eight times more than in the first test.
For the same network, the network alone with three seeds averaged, and the same definition,
Eq.~\eqref{eq:frontier}, the lever is 695 at $\mathrm{Re} = 40$ (Section~\ref{sec:cylinders}) and 10,300 at
$\mathrm{Re} = 100$, about 15 times more (14 times with interpolated times, 584 and 7,900). These levers come from two sessions,
in which the same network took 0.82 and 1.5~ms; timed in one session, it takes about 1.1~ms at both, and the factor is
25 (Appendix~\ref{app:cylinders}). This growth holds
against solvers that learn nothing from the labels: with the hybrids above among the settings, the lever goes from 695
to 576. At $\mathrm{Re} = 40$ a
steady solver replaces time marching; at $\mathrm{Re} = 100$ no uncorrected steady solution we tried errs by less than 12\% on
groups of 8. The factor between the two Reynolds numbers thus depends on the effort put into the
classical side. With our penalized solver at both Reynolds numbers it was 3.5 (8,600 against 29,900); with the steady
solver at $\mathrm{Re} = 40$ alone, 43. Two Reynolds numbers do not tell
whether the loss of accuracy is gradual or tied to the onset of vortex shedding, near $\mathrm{Re} \approx 47$ for a single
cylinder of infinite span~\citep{provansal1987benard}; a measurement at an intermediate Reynolds number would.

\section{What we do not claim}
\label{sec:limits}

We do not claim that the frontier holds in three dimensions: every case here is two-dimensional, and in three
dimensions a sparse direct factorization grows faster with the number of unknowns, which could move the Helmholtz
verdict. We do not claim it at high accuracy: our levers are measured at errors of 1 to 20\%, where learned operators
are known to compete~\citep{huang2026cost}. We do not claim it on other hardware: every time is on one
pinned CPU core, the same for both sides; another virtual machine already raised the levers at $\mathrm{Re} = 100$ by factors of 1.5 and 1.6. A GPU would change
both sides, not necessarily in the same proportion, and the
levers of the reuse side, which hinge on the cost of an attention pass, could rise. Queries are served one at a time:
batches would favour the networks on the flows (Appendix~\ref{app:cylinders}), and either side elsewhere. 

The positive side rests on one family of flows, groups of identical cylinders at two Reynolds numbers. At $\mathrm{Re} = 40$, labels and references
are solutions of the steady equations, and we did not establish that the flow around every group is steady
(Section~\ref{sec:cylinders}); the steady body-fitted solver, from a third-party code, divided the lever of our first
model by 5.2 at fixed references (Appendix~\ref{app:cylinders}). At $\mathrm{Re} = 100$, the unsteady
body-fitted solver that lowered our first lever also supplies the labels, the references and the classical times; we
checked it against a finer level of itself, on a published benchmark and, on eight of the 40 fresh groups, against a second
finite-element code written for this check. The two codes differ by 1.5\% on average, and the three errors that we judged with
both move by at most 0.3 points. The ranking of the models still depends on the reference: judged by our own penalized
references, the new labels would raise the error of the network (Appendix~\ref{app:cylinders}). 

We do not claim that reuse alone separates the two sides: the cases
that pay are also those whose equations are nonlinear in the unknown, whose outputs are forces on bodies where the
others are fields, and, at $\mathrm{Re} = 100$, whose solver marches in time; only the coupled problem of Section~\ref{sec:radiation},
nonlinear with a reused kernel, separates nonlinearity from reuse. Section~\ref{sec:reuse} shows that reuse lowers the
lever within a problem; it does not say what the lever of these flows would be with a
field as output, or against a method for the drag alone that reused work from one group to the next: ours, a
superposition of wake deficits, errs by 37.0\% at $\mathrm{Re} = 100$. We do not claim that the learned models
describe the flow: they predict mean
forces, and an accurate mean does not show that the shedding is right. On the wake of one cylinder, models that
predict the field directly lose almost all of the shedding power, which their pointwise error
hides~\citep{winkler2027nofree}. We do not claim the levers of the flows against every method for the drag. Against cheap steady solutions corrected by
a network trained on the same labels, about as accurate as our networks, these levers would be
about 300 to 600; at 16 cylinders, beyond the sizes of these labels, this hybrid errs by 9.2\% where our best network
errs by 10.0\%. We tuned no other reduced-order method.

We do not claim the lever beyond the group sizes
seen in training: at $\mathrm{Re} = 40$, on 20 groups of 64 bodies and 20 of 128, the models of our first protocol
fail, the variant with the cheap model alone erring by 32\% and 37\% and the network alone by 54\% and 78\%
(Appendix~\ref{app:cylinders}); at
$\mathrm{Re} = 100$, the models that saw 2 to 8 bodies miss the target at 16; the lever that we give at this size is
that of a base trained on 2 to 16, whose error is just above the target, and we tested no group beyond 16 bodies and
none denser than those of 8. Each learned model was trained with two or three seeds, and our
conclusions rest on gaps larger than the spread across them. We compared hierarchical attention, in pilots, only with full attention and Transolver-style slices, not with
recent low-rank bottlenecks~\citep{yang2026lrsa}. Finally, neither side is optimal: a faster classical solver would lower every
lever and a better learned model would raise it; the frontier is a measurement under frozen protocols.

\section{Related work}
\label{sec:related}

\paragraph{Measuring speed-ups.}
Reported speed-ups of learned solvers for fluid-related PDEs often rest on weak baselines, hence the rules of
comparing at equal accuracy or equal runtime against an efficient solver~\citep{mcgreivy2024weak}. At equal accuracy, learned operators compete only at low or
moderate accuracy and draw their gains from hardware, skipped sequential steps and direct prediction~\citep{huang2026cost}; they
repay their training after a few thousand queries on flows around several obstacles~\citep{zhang2026breakeven}. Our
positive case agrees with both: with labels from body-fitted solvers, its breakeven counts are about 3,600 queries at
$\mathrm{Re} = 40$ and 1,300 to 1,700 at $\mathrm{Re} = 100$ (Sections~\ref{sec:cylinders} and~\ref{sec:rule}). The counts are not directly comparable: \citet{zhang2026breakeven} predict
evolving fields on a GPU, we predict mean forces on one CPU core. We add what the classical solver reuses from one
query to the next, and the effect of strengthening the baselines first.

\paragraph{Hierarchical structure in learned models.}
Attention reads as a kernel integral operator whose kernel depends on the
input~\citep{kovachki2023neural,calvello2025continuum}, so its compressibility in space is not given by construction.
Hierarchical and multipole structure has entered networks~\citep{fan2019mnnh,li2020multipole,mcallister2025neural} and
attention~\citep{zhu2021htransformer,kang2027fma,liu2024hano,colagrande2025mano} and makes elliptic operators learnable
with proven sample bounds~\citep{boulle2023learning}; transformers also coarsen their inputs into patches, one level
for near and far tokens alike~\citep{dosovitskiy2021image}, restrict attention to shifted
windows~\citep{liu2021swin,herde2024poseidon} or to subdomains~\citep{feeney2025mondrian}, and the spectral decay of
PDE kernels motivates a global low-rank bottleneck~\citep{yang2026lrsa}. Cost comparisons rest on settings that
one study itself calls possibly unfair~\citep{koc2026ml} or on classical solvers that restart at each
query~\citep{sun2026bemformer}; we time ours against the classical solver with the same structure, and measure which
structure, a hierarchy or a window, each operator admits.

\paragraph{Distance priors in attention.}
Distance penalties in attention scores are generic locality priors: linear in the distance with fixed slopes in
language models~\citep{press2022alibi}, a learned function of log-spaced offsets within windows in
vision~\citep{liu2022swinv2}, linear with per-head scales, fixed or learned, in one neural PDE
operator~\citep{koupai2025enma}, and of a shape set by hyperparameters in another~\citep{devilleroche2026zeroshot}; a decay envelope of fixed form also scales a learned boundary kernel~\citep{sharpe2025globe}. Ours is the operator's own decay law, its exponent started at the kernel's value and then learned; we measure
that a learned hierarchy needs a local start, which this law provides, and that a steeper start does as well. A
penalty linear in the distance with learned scales, a form used by \citet{koupai2025enma}, keeps 83\% of the gain
if it starts as local (Section~\ref{sec:carry}).

\paragraph{Hybrid solvers.}
Hybrids learn one component, such as gas optics in radiative transfer~\citep{ukkonen2020accelerating}
or coarse-grid corrections~\citep{kochkov2021ml}, and keep the rest classical. We add the cost of such a hybrid against a strengthened solver.
T-matrices of isolated three-dimensional particles have also been learned~\citep{li2026spectral}; ours are tested
inside coupled arrays, at equal accuracy, where the exact coupling sets a floor on the run time.
Where the matrix changes at every query, the workload of Table~\ref{tab:cases}, learning can also speed up an
iterative solver without replacing it: a learned preconditioner avoids the set-up of algebraic
multigrid~\citep{osborne2026preconditioner}. We did not test this kind of hybrid.
Multi-fidelity models correct a cheap approximation with fewer accurate data~\citep{kennedy2000predicting}, and both
levels can be networks~\citep{meng2020composite}: the learned steady base of Section~\ref{sec:rule} is of this kind.
Training on the right mixture of fidelities reaches
the error of high fidelity alone with up to 6.3 times less compute for the data~\citep{setinek2026compute}; we compare
labels at a fixed number of groups, and only estimate the comparison at a fixed budget (Appendix~\ref{app:cylinders}).

\paragraph{Groups of bodies.}
A network trained on steady simulations predicts the lift and drag of one or two elliptic cylinders at $\mathrm{Re} =
20$ to 40 within 2\% on average~\citep{shahane2020sensitivity}. Pairwise force models of groups of
bodies meet a ceiling traced to the pairwise
assumption~\citep{akiki2017pairwise,seyedahmadi2022physics}, which we also find at $\mathrm{Re} = 100$
(Section~\ref{sec:rule}); training can outweigh the gain on one task~\citep{ozaki2022prediction}.

\section{Conclusion}
\label{sec:conclusion}

At equal accuracy, against classical solvers strengthened first, the learned models that pay in our cases are those
that replace the computation of a nonlinear flow: on groups of cylinders at
$\mathrm{Re} = 40$, a network trained on labels from a steady body-fitted solver predicts the mean drag about 700
times faster than this solver.
Its labels and training are repaid after about 3,600 queries. Where the classical solver can reuse its kernel, learned models, trained in four of these six cases, are at best 2.6
times faster with one query per medium, and every further query on the same medium lowers
this ratio. Reuse is therefore a diagnostic to be read for a given workload: which expensive operations recur, and how
often. It is not an established dividing line, since output and equations also change between the two sides of our
cases. Strengthening our own baselines divided three earlier speed-ups by 5.1 to about 70, at fixed references: the
classical side of a speed claim deserves the same effort as the learned side. Among the attention models that we tested on kernel
operators, a hierarchical attention shaped by the operator, kept local by a decay law in its scores, is the most
accurate at equal cost; it does not beat the classical solver with the same structure. At
$\mathrm{Re} = 100$, accuracy, not cost, is the hard part: models trained on 200 groups missed our 10\% target. Trained
on 1,600 groups labelled by an unsteady body-fitted solver, and started from a learned steady base, the network errs by
7.7\% on groups of 8 and is about 5,000 to 6,000 times faster than this solver; without the base, it errs by 8.3\% and is about 8,000 to
10,000 times faster. A solver may also learn from the same labels: cheap steady solutions corrected by a network
trained on them are about as accurate as our networks at both Reynolds numbers, at 300 to 600 times their cost. On these flows the learned model carried the errors of the solver that labelled it: with the same groups and the same
network, better labels removed a quarter of its error at $\mathrm{Re} = 100$ and a third at $\mathrm{Re} = 40$. For the network alone and one definition of the lever, against solvers that learn nothing from the labels, the lever
grows from about 700 at $\mathrm{Re} = 40$, where a
steady solver replaces time marching, to about 10,000 at $\mathrm{Re} = 100$, where no uncorrected steady solution we tried errs by
less than 12\% on groups of 8.

\bibliographystyle{unsrtnat}
\bibliography{references}

\section*{Declaration of LLM usage}
\textbf{Question:} Does the paper describe the usage of LLMs if it is an important, original, or non-standard component of
the core methods in this research?

\textbf{Answer:} [Yes]

\textbf{Justification:} Claude (Anthropic) implemented and ran the experiments, under protocols the author approved
before each measurement, and drafted and edited the text; the author checked every result and takes full
responsibility for the content.

\clearpage
\appendix
\counterwithin{table}{section}
\counterwithin{figure}{section}
\section{The protocol at a glance}
\label{app:protocol}

\begin{figure}[t]
  \centering
  \includegraphics[width=\linewidth]{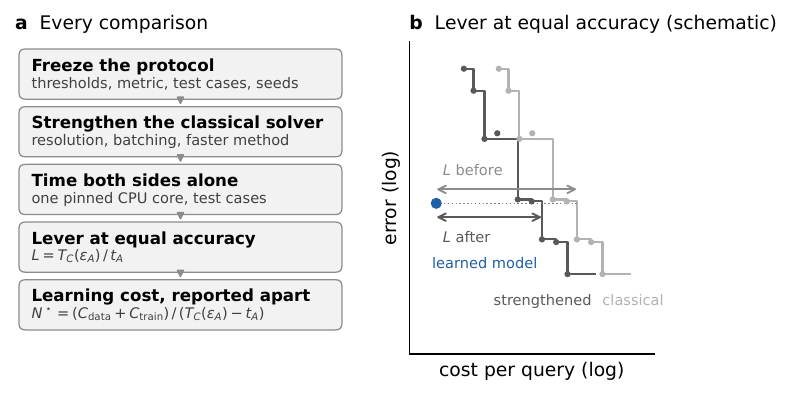}
  \caption{The protocol of every comparison. (a) The steps, in order; the learning cost is reported apart, with its
  breakeven count $N^\star$ (Section~\ref{sec:protocol}). (b) Schematic of the lever (Eq.~\ref{eq:lever}): the classical
  frontier $T_C(\varepsilon)$ of Eq.~\ref{eq:frontier} gives the time of the cheapest setting at least as accurate as
  the learned model. Strengthening the solver adds faster settings, moves the frontier to lower cost and shrinks the
  lever. Logarithmic axes; the points are illustrative, not measured.}
  \label{fig:protocol}
\end{figure}

Figure~\ref{fig:protocol} summarizes the steps of every comparison (a) and the lever at equal accuracy (b), as defined
in Section~\ref{sec:protocol}.

\section{What each imposed ingredient did}
\label{app:ingredients}

Table~\ref{tab:ingredients} compares each ingredient of Section~\ref{sec:carry} against a control trained with the same
data, budget and seeds. Table~\ref{tab:start} varies the law in the scores at the start of training: the error falls with the share of the
attention that the near tokens receive at the start, and no longer beyond the share of the kernel's law; at equal
share, an exponential law does slightly less well than the kernel's.

\begin{table}[t]
  \centering
  \small
  \setlength{\tabcolsep}{5pt}
  \caption{What the start of the scores decides, radiative transfer without scattering, 16,384 tokens: same model, data and 2,000 training steps. Errors: median and values of
  two seeds. The bias of Eq.~\eqref{eq:bias} starts at the exponent $\beta_0$, learned afterwards per head and layer. Near share: mean attention given to the 36 near
  tokens (0.64 under the exact kernel). Exponential: the bias $-\beta r / (2 \ell_0)$, with $\ell_0 = 2.3$ cells, set once so that the near share under uniform scores is that of HB. For reference, a model that reads the near tokens only errs by 19.0\%.}
  \label{tab:start}
  \begin{tabular}{@{}lrrrr@{}}
    \toprule
    & \multicolumn{2}{c}{Near share} & \multicolumn{2}{c}{Error (\%)} \\
    \cmidrule(lr){2-3}\cmidrule(l){4-5}
    Law of the distance at the start & at the start & trained & median & seeds \\
    \midrule
    none (H1, or $\beta_0 = 0$) & 0.003 & 0.004 to 0.005 & 23.4 & 22.7 to 24.1 \\
    $\beta_0 = 1$, slower than the kernel & 0.057 & 0.125 & 18.1 & 15.6, 20.6 \\
    $\beta_0 = 2$, the kernel's decay (HB) & 0.434 & 0.449 & 11.9 & 11.9, 12.0 \\
    $\beta_0 = 3$, steeper & 0.871 & 0.777 & 11.7 & 11.5, 11.8 \\
    exponential, same near share as HB & 0.438 & 0.469 & 13.9 & 13.8, 14.0 \\
    \bottomrule
  \end{tabular}
\end{table}

\begin{table}[t]
  \centering
  \small
  \setlength{\tabcolsep}{4pt}
  \caption{What each imposed ingredient did, against a control with the same data, budget and seeds. Errors in percent,
  in each case's measure: the field at 16{,}384 tokens ($\omega = 0.9$ with scattering), the drag ratios at 24 bodies,
  the far field on new groups of 16 obstacles; two seeds for radiative transfer, three otherwise. The last row compares
  two studies.}
  \label{tab:ingredients}
  \begin{tabular}{@{}lllrr@{}}
    \toprule
    Imposed by construction & Case & Control & Error & Control's \\
    \midrule
    hierarchy, no law (H1) & radiative transfer & near tokens only & 23.4 & 19.0 \\
    decay law in the scores (HB) & radiative transfer & H1 & 11.9 & 23.4 \\
    linear source path (LIN) & with scattering & HB & 10.5 & 39.5 \\
    relative pair geometry & cylinders & absolute positions & 13.1 & 28.6 \\
    Oseen wake law in the scores & cylinders & no wake law & 12.0 & 10.4 \\
    learned T-matrix, exact coupling & multiple scattering & end-to-end tokens & 3.0 & 70--91 \\
    \bottomrule
  \end{tabular}
\end{table}

\section{Models, data and solvers}
\label{app:models}

Each paragraph gives, for one problem, the data, what is learned and how, and the classical solver. Every time is
measured alone on one pinned CPU core, compilation excluded, as the median of repeated calls. The machines are cloud
virtual machines with two cores and 7~GB of memory (as reported in the last sessions that give levers of the main text: Intel Xeon at 2.3~GHz,
Python 3.13, JAX 0.12, SciPy 1.18); the flow simulations run in double precision. Their speed varied between
sessions by up to a factor of 1.8 (Table~\ref{tab:cylinders}); the levers of the cylinders therefore compare times
alternated within one session. They still change from one session to another: the session on all the test groups,
whose times are means of two calls, ran on an Intel Xeon at
2.1~GHz with 15~GB of memory and gives levers up to 1.6 times higher (Appendix~\ref{app:cylinders}).

\paragraph{Radiative transfer.}
The absorption is $\kappa = \tau_L\,(1 + \sum_{j=1}^{4} a_j\, g_j)$, with $\tau_L$ log-uniform on $[0.3, 30]$ and four
Gaussian blobs $g_j$ of width 0.05 to 0.12, peak excess $a_j \in [0, 9]$ and centres in $[0.1, 0.9]^2$. A source $e$
is a sum of 1 to 6 bumps of either sign plus white noise of amplitude 0.1. The exact operator is the kernel of
Section~\ref{sec:carry}, with optical depths in closed form. The models train on 160 media with 20 sources each (3,200
samples) and are tested on 32 unseen media with 2 sources each, at 4,096 and 16,384 tokens; the error is the relative
$L^2$ error of the field, averaged over the 64 test samples. H1, HB and W are transformers with 3 layers, width 64 and
8 heads, whose tokens carry $e$, $\log_{10}\kappa - 1$ and 22 position features; neither the optical depth nor the
kernel is given. They train with Adam, a warm-up then a cosine decay, 2,000 steps of one sample and a relative squared
loss, with two seeds. With scattering, the target $G = (I - \omega S)^{-1} K e$ is computed by conjugate gradients on
the exact operator to a relative residual of $10^{-8}$; LIN and HB train on the same media, with gradients clipped
at 1. The classical solver is a hierarchical quadrature on the partition of H1: the 36 near tokens are summed exactly,
and each far box of level $l$ is replaced by its $4^{\min(s, l)}$ sub-boxes, each reduced to its centre and the sum
of its sources; the depth $s$ trades accuracy for cost. Its optical depths are either in closed form, which assumes the
analytic medium known, an advantage the learned model does not have; or marched on the grid by the midpoint rule with
$\kappa$ interpolated bilinearly; or tabulated along 8 directions. With scattering, it applies the direct path, then
conjugate gradients started from zero. Without scattering and with depths marched on the grid, HB (0.840~s) is faster
than every setting tried; the cheapest takes 4.08~s, for an error of 1.95\%. With depths tabulated from $\kappa$ at
the tokens, a query, the tables and weights of one medium then one product, takes 0.60~s at $s = 0$ for an error of
1.96\% and 1.31~s at $s = 1$ for 0.41\%, against 0.79~s for HB timed in the same session (medians of nine interleaved
repetitions).

\paragraph{Helmholtz.}
We solve $\Delta u + k^2 n(x)^2 (1 + i\sigma(x))\, u = -f$ on a square with $u = 0$ on its boundary, for a vacuum
wavelength of 1 ($k = 2\pi$), with a five-point stencil at 15 points per vacuum wavelength (10 per shortest wavelength
for $n = 1.5$) and an absorbing layer of one wavelength, $\sigma$ rising quadratically to 3. The index is
$n = 1 + 0.5\,g$, with $g$ a sum of Gaussians of width 1.5 wavelengths, 6 per square of 8.5 wavelengths, normalized to
$[0, 1]$. The classical solver is SciPy's SuperLU with the better of the COLAMD and MMD\_AT\_PLUS\_A orderings, one
factorization and one solve per medium. Nothing is learned: we time one pass of HB at the same number of unknowns.

\paragraph{Multiple scattering.}
Radial inclusions have $n^2 = 1 + \sum_j c_j \exp(-|x - x_j|^2/(2 s^2))$, a half-width of one wavelength and contrasts
$c_j \in [0.3, 0.5]$, under a plane wave along $x$, in groups of 4, 8 and 16; their T-matrices are tabulated, and the
reference is a five-point grid with a sponge of two wavelengths, at 30 and 40 points per wavelength, extrapolated.
Free-form rods are dielectric, of radius 0.15 to 0.35 wavelength, permittivity 2 to 6 and 2 to 4 shape modes, in
arrays of $4 \times 4$ under a TM plane wave along $x$; the far field is sampled at 64 angles. In the hybrid, the
T-matrix of an isolated rod is learned by a dense network (8 shape features, 4 hidden layers of 256, GELU, a
$9 \times 9$ complex output), trained on 20,000 shapes labelled at 48 nodes, with Adam, 20,000 steps, batches of 256
and a learning rate of $10^{-3}$ in cosine decay, three seeds; the coupling (Foldy--Lax at order 4) and the far field
are computed exactly. The classical solver computes each T-matrix by a boundary integral (M\"uller formulation, Kress
quadrature, Maue formula) with 8 to 32 nodes per rod, coupled at order 3 to 6; the reference is the boundary integral
at 96 nodes per rod. The error is the relative $L^2$ error of the far field, averaged over 40 new arrays. The
end-to-end token models of Section~\ref{sec:scattering} train on 600 arrays of 1 to 4 rods per side.

\paragraph{Groups of cylinders.}
The labels of Section~\ref{sec:cylinders} are solutions of the steady equations, computed with the finite-element
solver of Appendix~\ref{app:cylinders}. Those of the first protocol come from a simulation with Brinkman penalization
in a pseudo-spectral vorticity formulation, in a box
of 40 by 36 diameters with an outflow layer of 4 diameters, at 12 points per diameter, started from rest, with the
forces averaged over $t \in [20, 30]$ in units of $D/U$. Among our penalized settings, judged against references
computed like the labels (Table~\ref{tab:cylinders}), the start from rest at 8 points per diameter errs by 2.9\% on
average and 3.7\% at most; the warm starts average
the forces over $t \in [10, 15]$; the Newton--Krylov solver is preconditioned by the inverse of the viscous operator
and started from the same warm start, and its relative residuals after 300~s are $4.4 \times 10^{-4}$ and
$1.3 \times 10^{-3}$. Had the time-marching labels been produced at 8 points per diameter (15.3~s), the designated model would repay its
cost after about 25,200 queries against the steady solver, on the six groups of Appendix~\ref{app:cylinders}. Groups are drawn at the density of
the groups of 8, in a rectangle of area $10\,N D^2$, with centres at least 2.5 diameters apart. The models train on
400 groups of 2 to 8 bodies and 200 of 9 to 16, augmented by their mirror images; the set of 2,400 groups adds 1,200
groups of 2 to 8 bodies and 600 of 9 to 16, drawn in the same way. Learned: a common initial token
vector, a relative pair embedding (a small network on the displacement, the distance, Fourier features of the
displacement and an indicator of $i = j$), the weights of a transformer with 3 layers, width 64 and 4 heads, and the
amplitude of the wake bias in the variants that have one. Not learned: the simulations, the steady solver, the form of
the bias (Oseen's far-wake law) and the cheap model. Every variant trains with the same settings, without tuning: Adam, 4,000 steps, batches of 64 groups
padded to 16 tokens, a learning rate of $10^{-3}$ in cosine decay and an output initialized at zero, three seeds. For
the test of the rule (Section~\ref{sec:rule}), the models train on 200 groups of 2 to 8 bodies simulated at
$\mathrm{Re} = 100$ with 12 points per diameter, the forces averaged over $t \in [50, 90]$, and are tested on 40 groups
referenced at 16 points per diameter. Against this reference, the cheapest setting below 10\% runs at 12 points per diameter over
$[30, 60]$ (8.1\% in 144.5~s). The pilot's reference, on four groups, averaged the forces over $t \in [90, 150]$ at 16 points per diameter (against it, the cheapest setting below 10\% ran
at 12 points per diameter over $[50, 90]$: 9.2\% in 216.8~s), and the pilot was frozen
with a support threshold of 100 and a refutation threshold of 10. In Oseen flow at $\mathrm{Re} = 0.1$, the classical solver is the method of
fundamental solutions with 4 to 16 sources per body. For the first tests with more data (Appendix~\ref{app:cylinders},
Table~\ref{tab:re100first}), 200 more groups are drawn and simulated like the first 200, and the network alone trains on
nested sets of 100, 200 and 400 groups with the same settings; each of the two later test sets has 40 fresh groups
of 8 bodies, referenced like the first. Errors are those of the mean prediction of three seeds. The coarse simulation
runs at 4 points per diameter from rest to $t = 60$, with forces averaged over $[30, 60]$; its interaction ratios
replace the cheap model as input and base of the network. At the error of a learned model, the classical time is
interpolated in log-log between the two measured settings that bracket this error; learned and classical times are
alternated in one session. For the $2 \times 2$ design of Section~\ref{sec:rule}, the 1,600 labelled groups are the 400
above and 1,200 new ones of 2 to 8 bodies. The 4,000 groups of the base are these 1,600 and 2,400 others. The base has
the architecture of the network alone. The network it feeds has that of the model with a coarse simulation, whose
ratios are replaced by those of the steady solution, computed during training and predicted by the base at inference.
The training settings do not change.

\section{The coupled radiation and temperature problem}
\label{app:coupled}

In every cell,
\begin{equation}
  c\left(\alpha\,\frac{G}{\rho_A} - T^4\right) + q - h\,(T - T_{\mathrm{ext}}) = 0,
  \qquad G = A\,T^4,
  \label{eq:coupled}
\end{equation}
where $A = (I - \omega S)^{-1}K$ is the response operator of Section~\ref{sec:carry}, $\rho_A$ its spectral radius,
$\alpha = 0.9$ the reabsorbed fraction, $q \ge 0$ a heat source, and $c = h = T_{\mathrm{ext}} = 1$. The problem is
monotone in $e = T^4$ and has a unique solution. All methods share the same Anderson-accelerated fixed point and a
local Newton step per cell; only the radiative operator changes. The hybrid computes the medium path of LIN once and
one source path per iteration. The classical solver uses the hierarchical quadrature of the reference bench, its
transmissions computed once per medium, and advances the scattering iteration together with the temperature (one
product per iteration). Errors are measured on the temperature rise, $|T - T_{\mathrm{ref}}|/|T_{\mathrm{ref}} -
T_{\mathrm{ext}}|$, against a solve with the exact dense operator, on 8 samples in 4 unseen media.

The comparison holds only with a consistent classical solver. With the exact $\rho_K$ in its scattering solve, the error of the
quadrature, whose dominant eigenvalue is 1.8\% too low at depth 0, is amplified by about
$1/(1-\omega) = 10$ on the dominant mode, which carries positive fields: its operator error on $T^4$ is 0.149, against
0.017 when it uses its own spectral radius.

\section{Groups of cylinders in detail}
\label{app:cylinders}

Table~\ref{tab:steadyforty} gives the 40 groups of Section~\ref{sec:cylinders} against the steady references: the
learned models, with both kinds of labels, and the settings of the steady solver. Tables~\ref{tab:cylinders}
and~\ref{tab:steady} give the first protocol: every learned variant and control at 8, 16 and 24 bodies with our
time-marching settings, and the six groups of its test against the steady references. Tables~\ref{tab:re100}
and~\ref{tab:re100first} give the groups at $\mathrm{Re} = 100$.

\paragraph{The steady solver.}
The steady problem is that of the labels in primitive variables: in the periodic box, the Navier--Stokes equations
with the forcing $\lambda(x)\,((1, 0) - u)$ of the outflow layer, no slip on the cylinders and a periodic pressure.
We discretize it with Taylor--Hood elements (velocity of degree 2, pressure of degree 1) on triangles fitted to the
cylinders by curved edges, generated for each group by Netgen and refined around the group and in its wake. Each
query starts from one Oseen solve with a uniform advecting velocity and one Picard iteration, then runs Newton's
method to an error of $10^{-5}$ with a sparse direct solver; the forces on each body are the residual of the
equations tested with a unit velocity on its boundary, and a ratio divides by the drag of an isolated cylinder
computed with the same setting, as for the penalized solver. A setting is three mesh sizes (on the cylinders, around
the group, far away), from 0.35, 1.4 and 4 diameters to 0.045, 0.22 and 2 (about 7,000 to 92,000 unknowns for 8
bodies). Variants impose 2, 1 or 0 Newton iterations; those with 1 or 0 are cheaper but err by up to 14\% on a
group of the first test, where the rule below does not retain them. A query is timed whole, from the geometry to the forces: at the
coarsest retained setting, the meshing takes 16\% of it. The references use cubic velocity elements and Newton's
method to $10^{-10}$ (135,000 to 138,000 unknowns per group); a coarser level differs by 0.09\% on average (0.11\%
at most) on the six groups of the first test, and by 0.08\% on six of the 40 groups. On the two groups for which we
had run the penalized solver to 90 convective times, its late averages are within 2.6\% and 3.9\% of the steady
ratios. These runs do not establish that the two flows are steady: the largest peak-to-peak lift over the bodies,
taken over the last 15 convective times, was still 0.94 and 0.63 times its value over the 15 before. For an isolated cylinder, the penalized drag is 1.794, 1.692 and 1.649
at 8, 12 and 16 points per diameter, an observed order of 1.5 that extrapolates to 1.567; the steady solver gives
1.570. On the benchmark of \citet{schafer1996benchmark}, the same code gives a drag coefficient of 5.5797 with
20,054 unknowns, inside their reference interval of 5.57 to 5.59. The scale of settings, the element order and the tolerance of the references, and the
criteria were frozen before the code was installed; the coarsest setting, the variants and the mesh sizes of the
references were fixed after the solver had been assembled on the benchmark, an isolated cylinder and two training
groups, and before it ran on the six groups. For groups whose last body lies beyond 18 diameters, the refined zone extends to 4 diameters behind this
body. The labels
of Section~\ref{sec:cylinders} use the mesh sizes 0.18, 0.8 and 4 with Newton's method to $10^{-5}$: on 16 training
groups of 2 to 16 bodies they differ by 0.3\% on average, and 0.5\% at most, from the setting 0.09, 0.45 and 3, and
the 2,400 label solves all converged, in 3 to 7 iterations.

\paragraph{The 40 groups: rule, timing and learning cost.}
The 40 test groups of 8 bodies were drawn with a new seed after the protocol, its thresholds, the code and the
verdict script had been frozen. No model was selected on them: each network trains once per seed, with the settings
of the first protocol. For the network alone, with the predictions of its three seeds averaged, the retained classical
setting follows Eq.~\eqref{eq:frontier} on the mean error; for the designated model, the rule on mean and maximal
errors given below. Times are medians of nine measurements, three rounds over the first three of the 40 groups,
alternated in one session on a pinned core. The nine timings of the network range from 0.7 to 2.2~ms and those of
the retained setting from 0.51 to 0.76~s; resampling the nine pairs gives the 95\% interval of 495 to 801 for the
lever, by 10,000 draws as by the exact enumeration of the 24,310 distinct ones. Its lower bound is fragile: 2.3\% of
the draws fall below it, at 461 or less. Round by round the lever is 447, 737 and 714. The two networks of this architecture, timed at
0.82 and 0.92~ms in the session, differ by 12.5\%; with their 18 timings pooled the lever is 620. This interval and
these readings were computed after the verdict and are not frozen criteria. Each of the 600
labels was timed as a whole query, meshing included, in a process alone on its core; the training of the first seed
of each model was timed alone, and the other seeds are counted at this price. The 1,800 added labels are counted at
the mean price of the first 600 for the same number of bodies, from 0.9~s for 2 bodies to 2.3~s for 16. The count
leaves out the isolated cylinder that normalizes the ratios, the loading of the data and the development of the
method. Three criteria were frozen: the ratio of the errors of the network trained on steady and on time-marching
labels (0.64, supported at 0.85 or less), its breakeven count (3,600, supported at 10,000 or less) and the ratio of its
errors with 2,400 and 600 groups (0.71, 95\% interval 0.63 to 0.79, supported at 0.75 or less). A second
recomputation from the raw outputs, run without access to the verdict, gives the same numbers. On the six groups of the first test, the network trained
on steady labels errs by 3.3\% against the steady references, and by 1.9\% with 2,400 groups. In the decomposition of
Section~\ref{sec:cylinders}, the error of a group, a vector over its bodies, is projected on the difference between
the references computed like the time-marching labels and the steady ones; the aligned part and the remainder,
divided by the norm of the steady drags, are averaged over the six groups. Over these groups the remainder ranges
from 1.5\% to 4.2\% for the first network and from 1.5\% to 4.9\% for the network trained on steady labels. With 2,400
groups the aligned part is $-0.4\%$ and the remainder 1.8\%. Over the 600 training groups, the gap between the two kinds of labels is 1.0\% for 2 bodies, 3.4\%
for 8 and 4.5\% for 16.

\paragraph{First protocol: the designated model.}
The first protocol labelled the training groups by direct simulation (Brinkman penalization, pseudo-spectral
vorticity) at 12 points per diameter, started from rest, with the forces averaged over 20 to 30 convective times,
within 1.9\% on average (3.1\% at most) of a simulation at 24 points per diameter; labelling a group of 8 takes
54.7~s on one CPU core (Appendix~\ref{app:models}). A $2 \times 2$ design adds to the network of
Section~\ref{sec:cylinders} an Oseen wake bias in the attention scores and a cheap model, a coupled superposition of
wake deficits, given as input and used as a base; the variant with both was designated before the test
(Table~\ref{tab:cylinders} gives every variant and classical setting). On 40 unseen groups of 8 bodies, the designated
model errs by 5.8\% against these labels (6.2, 5.9 and 5.2\% over the seeds), below the target of 10\% fixed in advance;
the cheap model alone errs by 27.1\%. Its inference takes 8.7~ms, of which 8.4~ms are spent in the cheap model,
written in Python.

\paragraph{First protocol: cost against our own solver.}
Against the label setting, the designated model is 6,300 times faster. We then accelerated the solver by its method
and its resolution, on six new groups of 8 bodies, with references computed like the labels, on which the designated
model errs by 5.45\% (Table~\ref{tab:cylinders}): warm starts from superposed isolated wakes err more than the learned
model, a steady Newton--Krylov solver on the penalized equations did not converge within 300~s, and from rest the
resolution sets the error more than the run length. The cheapest of the ten settings we tried that is at least as
accurate runs at 6 points per diameter and averages the forces over 10 to 15 convective times. Timed alternately with
the learned model in one later session, it takes 5.2~s against 11.7~ms: a lever of 446, 14 times less than against the
label setting.

\paragraph{First protocol: the steady solver on six groups.}
The converged solution of the steady solver gives steady references for the six groups; the references computed like
the labels sit 3.7\% from them (4.3\% at most), since they average a transient at a finite resolution (on two groups,
forces averaged over $t \in [20, 30]$ and $[60, 90]$ differ by 2.2\% and 2.6\%). Against the
steady references, the designated model errs by 5.9\% and the network alone, with neither bias nor cheap model and
the predictions of its three seeds averaged, by 4.2\%; our penalized settings err by 5.5\% to 10.1\%; the steady
solver errs by 3.5\% at its coarsest setting, in 0.44~s per group with the meshing, and by 0.1\% at its finest, in
18~s (Table~\ref{tab:steady}). Timed alternately in one session, the designated model (9.4~ms) is 47 times faster
than the cheapest classical setting at least as accurate, and the network alone (0.95~ms) 460 times; the comparison
was frozen before the steady solver ran on these groups. On the 40 groups of Section~\ref{sec:cylinders}, these two
levers are 36 and 347 (Table~\ref{tab:steadyforty}): the variant of the coarsest setting with one Newton iteration
becomes accurate enough on average (4.1\% in 0.32~s), and the maximal error of the designated model, 8.0\% on six
groups, is 12.9\% on 40. The lever of 347 is fragile: its setting passes by 0.02 points and is retained in 54\% of the
resamples of the 40 groups, the lever being 446 or 510 in the others. Six groups did not fix the step of the classical frontier on which a model lands, and a rule
on the maximal error depends on the size of the sample.

With the references computed like the labels, the steady solver divides the lever of the designated model by 5.2 and
leaves that of the network alone at 8,200, since this network sits 3.3\% from references that are themselves 3.7\%
from the steady state, closer than any steady setting. From the label setting to the steady solver on the 40 groups,
the speed-up of the designated model has been divided by about 175. At fixed references the
division is 73 to 90, depending on the sessions compared (14 then 5.15, chained, or 6,300 against 70); resampling the
nine paired timings of the second factor moves the chained value between 68 and 87. The steady references bring the
division to 109 to 135 on the six groups, by the same two readings, and the 40 groups to about 175. Counting the 600 label
simulations and 450~s of training, this model repaid its cost after about 87,000 queries; with steady labels the
count is about 4,200. The designated variant is the least accurate of the four and the slowest: the Oseen bias raises
the error and the cheap model brings no consistent gain (Section~\ref{sec:carry}); without the cheap model, the
network with the bias runs 28 times faster, 0.31 against 8.7~ms, timed together.

\paragraph{First protocol: retention rule and timing.}
A classical setting is retained for the designated model if its mean and maximal errors on the six groups are at
most those of the model, averaged over three seeds, and, for a penalized setting, if an isolated cylinder at its
resolution reaches a steady drag; for the network alone, with the predictions of its three seeds averaged, the rule
is Eq.~\eqref{eq:frontier}, on the mean error. Times are medians of nine measurements, three rounds over three of
the six groups, alternated in one session on
a pinned core. Against the steady references, both models face the coarsest steady setting with 2 Newton iterations
(Table~\ref{tab:steady}); with Eq.~\eqref{eq:frontier} alone, the designated model would face the variant with 1
iteration, for a lever of 40. No penalized setting is as accurate as the network alone (the best errs by 5.5\%):
without the steady solver its lever would exceed 9,300, and that of the designated model would be 1,200.

\paragraph{First protocol: references computed like the labels.}
Before the steady solver, both sides were judged against references computed like the labels (12 points per
diameter, forces averaged over $[20, 30]$), which sit 3.7\% from the steady references. Under this earlier protocol
(Table~\ref{tab:cylinders}), the cheapest penalized setting at least as accurate as the designated model runs at 6
points per diameter over $[10, 15]$, for a lever of 446 (436 and 361 in two later sessions). This accuracy threshold was set
after a first pilot had used the error of the most accurate learned variant; with the maximal error compared seed by
seed, this setting fails for two seeds of three, and the lever becomes 571. The network alone, with its three seeds
averaged, errs by 3.3\% in 0.77~ms; among the settings above and three added at 7 and 8 points per diameter to
bracket this error, the cheapest at least as accurate runs at 7 points per diameter over $[15, 20]$ (3.2\%, 6.7~s),
for a lever of 8,600. This comparison was frozen before the three added settings were run and before the predictions
on the six groups were computed. The margin is thin: the retained setting passes by a tenth of a point on six groups, and its
neighbours at 6 and 8 points per diameter would give 4,900 and 12,000. One seed alone errs by 4.0\% (mean of the
three seeds) in 0.28~ms and is 23,600 times faster than the setting at 6 points per diameter. Under this protocol,
the steady solver reaches the accuracy of the designated model in 0.66~s, against 3.4~s for the penalized setting
timed in the same session: the lever falls from 361 to 70, a factor of 5.2 (4.2 to 6.3 over the nine paired
measurements). The protocol had frozen two thresholds for this factor: below 2, our penalized baseline held; at 5 or
more, it was weak. It was weak (5.15), by a margin smaller than the paired range. The steady solver leaves the lever
of the network alone unchanged, at 8,200 in this session: the most accurate
steady setting errs by 3.66\% against these references, more than the 3.3\% of the network, because the references
themselves are not steady. Of the four levers measured with and without the steady solver, this is
the only one left unchanged (Section~\ref{sec:frontier}); it is tied to references that were not converged:
against the steady references, the same solver lowers the lever of this network from more than 9,300 to 460.

\paragraph{First protocol: breakeven.}
The breakeven count of 87,000 brings the retained steady setting back to the earlier session,
in which the labels and the training were timed: 0.39~s instead of 0.44~s, by the ratios of the times of penalized
settings timed in both sessions (14.2 over 11.5~s, then 15.3 over 21.1~s), against 8.7~ms for the learned model. Against the penalized setting of the earlier
protocol (3.8~s in the earlier session), the count was about 8,900.

\begin{figure}[t]
  \centering
  \begin{minipage}[c]{0.52\linewidth}
    \includegraphics[width=\linewidth]{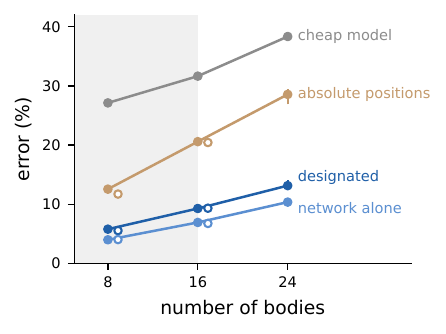}
  \end{minipage}\hfill
  \begin{minipage}[c]{0.45\linewidth}
    \caption{Groups of cylinders at $\mathrm{Re} = 40$, first protocol (time-marching labels): mean error on the drag
    ratios of a group against the number of bodies. Filled: test groups fixed before training (40 groups of 8 bodies, 20 of 16 and 10 of 24); open: new groups
    drawn after the first verdict, networks only; bars: range over three seeds. The networks were trained on 2 to 16
    bodies (shaded).}
    \label{fig:bodies}
  \end{minipage}
\end{figure}

\paragraph{First protocol: new and larger groups.}
The test groups of 8 and 16 bodies were those of an earlier model, whose per-group errors we had examined before
fixing the first protocol; on 40 new groups of 8 and 20 of 16 drawn afterwards, the trained models err 0.93 to 1.13 times
as much (5.5\% and 9.3\% for the designated model; Figure~\ref{fig:bodies}). On 10 groups of 24 bodies, outside the
training range, the designated model errs by 13.1\%, against 38.4\% for the cheap model, and the other networks with
relative geometry by 10.4\% to 12.0\%; from 16 to 24 bodies the error of the designated model grows by a factor of 1.4, a growth that our frozen
criterion left undecided. The relative geometry carries the extrapolation: the same architecture fed absolute
positions errs 2.1 to 2.3 times more at 24 bodies. Far beyond the training range, at 64 and 128 bodies, every model
fails (Section~\ref{sec:limits}).

\begin{figure}[ht]
  \centering
  \includegraphics[width=0.55\linewidth]{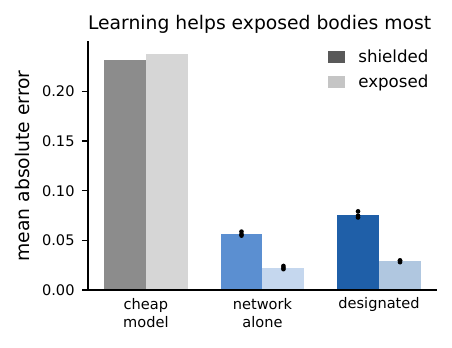}
  \caption{Groups of 16 cylinders at $\mathrm{Re} = 40$ (20 test groups), first protocol: mean absolute error of the drag
  ratio of
  shielded bodies (another body upstream within one diameter laterally, 60\% of the bodies; solid) and of exposed
  bodies (light); bars are means over three seeds for the networks, dots single seeds.}
  \label{fig:sheltered}
\end{figure}

\paragraph{First protocol: where the errors sit.}
Which bodies does the model get wrong? We call a body shielded when another body of its group lies upstream within
one diameter laterally, a criterion fixed before any per-body error was computed. On the 20 test groups of 16 bodies,
60\% of the bodies are shielded (mean drag ratio 0.62, against 1.10 for exposed bodies); they carry 89\% of the
designated model's squared error; their mean absolute error is 12\% of their drag, against 3\% for exposed bodies
(Figure~\ref{fig:sheltered}). The cheap model errs about as much on both classes, so learning divides the error of
exposed bodies by 8.2 and that of shielded bodies by 3.1: the error that remains lies in the wakes. The pattern holds
for lateral bands of half a diameter and of one and a half, and for the network without bias or cheap model.

\paragraph{First protocol: beyond the training range.}
The test uses 20 groups of 64 bodies and 20 of 128, drawn at the density of the training groups, simulated in boxes scaled to
keep the lateral confinement of the groups of 8 and labelled as in training. On these groups, the variant with the cheap model alone
errs by 31.8\% and 36.8\% and the network alone by 54.0\% and 77.8\% (mean predictions of three seeds). A local
attention, in which each body reads its 8 nearest neighbours one by one and then one summary per box of 12 by 3
diameters, trained on the same data with the cheap model, errs by 29.1\% and 37.3\%; within the training range, it
errs 1.6 times more than full attention.

\paragraph{Reynolds 100: the unsteady body-fitted solver.}
The unsteady problem is that of the penalized solver, in the same periodic box with the same outflow layer. The code and
the meshes are those of the steady solver above, with velocity elements of degree 2 or 3 and pressure elements one
degree lower. The flow starts from a uniform velocity; viscosity and pressure are implicit and convection is
extrapolated, at second order in time, so that one matrix is factorized once per query. The forces are the residual of
the equations tested with a unit velocity on each body, time derivative included. On the unsteady benchmark 2D-2 of
\citet{schafer1996benchmark}, the code gives a mean drag coefficient of 3.200 and a Strouhal number of 0.301; the finest
level in the tables of the FeatFlow page~\citep{featflow2d2}, which announces newer values that we did not use, gives
3.188 and 0.302. The references use cubic velocities, mesh sizes of
0.18, 0.8 and 4 diameters (about 29,000 unknowns) and a time step of 0.0125; the forces are averaged over
$t \in [50, 150]$, with weights that taper over one cycle at each end. Marched again on a finer level (0.125, 0.6 and 4
diameters, time step 0.01), six groups drawn to compare the solvers differ by 0.74\% on average and 1.32\% at most, and
two groups of the pilot by 2.4\% each: 1.2\% on average over the eight. The average is not fully settled either: over
the 120 groups, the two halves of the window differ by 2.6\% on average, by more than 5\% on 13 groups and by 14.5\% at
most. Judged against either half, the order of the models and the retained settings do not change. An isolated cylinder has a drag
coefficient of 1.358 and a Strouhal number of 0.167 in this box; our penalized solver, at 16 points per diameter, gives
1.576 and 0.16.

As a competitor, the solver has five discretizations, kept for their cost among ten tried on the four groups of the
pilot, and five averaging windows, from $[10, 20]$ to $[30, 60]$. A drag ratio divides by the drag of an isolated
cylinder, averaged either over the same window, as in our first protocol, or over a long time, once for all queries. An
isolated cylinder starts to shed late, so dividing by its short-time average adds a transient error. The two changes add
up. On the groups of test C, at the error of our first network (11.9\% against the new references), our penalized
solver takes 136~s with the first normalization and 45~s with the second; the body-fitted solver takes 19.1 and 6.4~s. A march that
diverges starts again from rest with a time step smaller by a fifth. At the setting of the labels, this happened to 11
of the 40 marches on each test set; the lost steps count in the time and add 14\% to the march of the retained setting.

The steady competitor is the steady solver on its second mesh with two Newton iterations, 0.87~s per group, at one
effective Reynolds number. We took 40, the closest to the labels among 20, 25, 30, 40 and 50 on 100 training groups.
Tuned afterwards on two of the test sets, the steady solution would still err by 12.4 and 12.5\%. Averaging each march
with this steady solution completes the list: 101 settings.

\paragraph{Reynolds 100: a second code.}
The labels, the references and the classical times at $\mathrm{Re} = 100$ come from one solver. To check the references, we
computed those of the first eight fresh groups again with a second code. A separate instance of the AI model that ran our
experiments wrote it from a statement of the problem and of the method, and was given neither the first solver nor its results. The
code uses scikit-fem~\citep{gustafsson2020scikitfem} on Gmsh meshes~\citep{geuzaine2009gmsh}, with quadratic velocities and linear
pressures on curved triangles (103,000 to 115,000 unknowns) and a third-order time scheme. On the benchmark 2D-2, its mean drag is
within 0.2\%, its extreme lifts within 0.6\% and its Strouhal number within 0.1\% of the values of the FeatFlow page. In the box, an
isolated cylinder has a drag coefficient of 1.353 and a Strouhal number of 0.167. On the eight groups, the two finest levels
of this code differ by 0.6\% on average. The groups, the comparison script and two thresholds were frozen before it ran on them.

Averaged over $[50, 150]$, the drag ratios of the two codes differ by 1.5\% on average over the eight groups (95\% interval 0.7 to
2.3\%; threshold 3\%) and by 3.1\% at most. Judged by the second code instead of the first, the designated model errs by 9.5\%
instead of 9.3\% on these groups, the network alone by 8.7\% instead of 9.0\% and the retained march by 8.4\% instead of 8.3\%:
no error moves by one point, the frozen threshold, and the same march is retained with either code. Part of the difference is the
discretization error of our references: the finer level of the first solver is closer to the second code on each of the
five groups where we have it, 1.1\% away on average against 2.3\% for our references. These are two groups of the pilot and the
three fresh groups with the largest differences, marched on this level after the verdict. The drift of the averages from one
half of the window to the other is largely common to the two codes (correlation 0.88 over the 64 bodies).

\paragraph{A cheap solution corrected by the training labels.}
Table~\ref{tab:assisted} gives a competitor that uses the same labels as the networks. The cheap solution is that of
the steady solver on its two coarsest meshes at $\mathrm{Re} = 40$ (one Oseen solve and one Picard iteration, then no
Newton iteration or one), and the steady solution at an effective Reynolds number of 40 at
$\mathrm{Re} = 100$. The regressions are fitted by least squares on all the bodies of the training groups (600 groups
at $\mathrm{Re} = 40$, 1,600 at $\mathrm{Re} = 100$): affine in the drag ratio of the body, or with its square and
that of the lift ratio. The network
correction has the architecture and the training of the network alone, with the cheap solution as input and starting
point, three seeds averaged. At $\mathrm{Re} = 100$, it is the network of the designated model, which was trained on
computed steady solutions. The protocol was frozen before
these computations; it asked for a lever of at least 100 for the network alone at both Reynolds numbers. Times are
those of the sessions of Tables~\ref{tab:steadyforty} and~\ref{tab:re100}, plus one pass of the network where there is
one.

With these hybrids among the settings, Eq.~\eqref{eq:frontier} gives 695 at $\mathrm{Re} = 40$; at $\mathrm{Re} =
100$, it gives 576 for the network alone and 6,000 for the designated model. Over 10,000 paired resamples of the
groups, the hybrid is retained 13, 83 and
41\% of the time for these three models. With a classical time interpolated between the settings that bracket the
error of the model, the levers are 312, 576 and 383. Over the 120 groups at $\mathrm{Re} = 100$, the hybrid errs by
7.5\%, against 7.7\% for the designated model and 8.1\% for the network alone: Eq.~\eqref{eq:frontier} would retain it
for both. In the later session described below, at $\mathrm{Re} = 100$, the hybrid costs 648 times the network alone
and 341 times the designated model.

\begin{table}[t]
  \centering
  \small
  \setlength{\tabcolsep}{5pt}
  \caption{A cheap solution corrected by the labels of the networks: mean drag error on the 40 test groups, in percent, and time per group. Two and four coefficients: least squares on the bodies of the training groups. Network: the network alone, fed with the cheap
  solution. For comparison, the network alone errs by 2.7\% at $\mathrm{Re} = 40$ and 8.3\% at $\mathrm{Re} = 100$, the designated model by 7.7\%.}
  \label{tab:assisted}
  \begin{tabular}{@{}lrrrrr@{}}
    \toprule
    & & \multicolumn{4}{c}{Error (\%), by correction} \\
    \cmidrule(l){3-6}
    Cheap solution & Time & none & 2 coefficients & 4 coefficients & network \\
    \midrule
    \multicolumn{6}{@{}l}{\emph{$\mathrm{Re} = 40$}} \\
    Coarsest mesh, no Newton iteration & 0.24~s & 10.2 & 8.5 & 8.0 & 2.9 \\
    Second mesh, no Newton iteration & 0.30~s & 8.9 & 8.5 & 8.1 & not run \\
    Coarsest mesh, 1 iteration & 0.32~s & 4.1 & 3.9 & 3.9 & not run \\
    \multicolumn{6}{@{}l}{\emph{$\mathrm{Re} = 100$}} \\
    Steady solution, one adjusted viscosity & 0.87~s & 12.8 & 11.3 & 11.1 & 7.8 \\
    \bottomrule
  \end{tabular}
\end{table}

\paragraph{Reynolds 100: labels, learned base and timing.}
The labels use cubic velocities, mesh sizes of 0.35, 2 and 6 diameters, a time step of 0.02 and the window $[25, 50]$,
with the long-time normalization. They sit 5.4\% from the references on the 40 fresh groups. They take 11.9~s per group
of 2 to 8 bodies on average, two groups at a time, 5.3 core-hours in all; 191 of the 1,600 marches had to start again with a
smaller time step, and all then completed. For 8 bodies, such a label takes
16~s, against 204~s for a penalized label in the same session. The steady solutions of the 4,000 groups take 1.1~s each.
On the fresh groups, the learned base is 2.2\% from the solutions it learned to predict. Replacing it by the computed
solution at inference does not help the designated model (7.8\% against 7.7\%). The base alone errs by 12.8\%, like the
steady solution. One seed alone errs by 8.6 to 9.1\% with the base and by 9.3 to 9.4\% without.

The design and its thresholds were frozen before the first label, the verdict script before the first training, and the
40 groups were drawn with a new seed. The criteria asked the designated model for an error below 10\% at the upper end of a 97.5\% interval (8.9\%
was measured), and for a lever above 3,000, with at least 1,000 at the lower end of a 95\% interval (4,500). Times are
medians of nine measurements, three rounds over three of the 40 groups, alternated in one session on a pinned core. The time of
a march is measured over 10 convective times and extended to the end of its window; a network trained on 400 groups has
the time of the same architecture trained on 1,600. The learned times range from 1.1 to 1.7~ms for the three passes of the network alone and from 2.1 to 3.0~ms for the six passes with the
base. A first timing session was discarded whole and run again, before any learned error had been read: one of its 81
measurements, on our penalized solver, failed the frozen criterion on processor share. Over 10,000 paired resamples of
the 40 groups, the window $[25, 40]$ is retained 89\% of the time for the designated model. For the network alone, the
windows $[25, 40]$ and $[20, 30]$ are retained 61\% and 39\% of the time.

Over 120 groups, these 40, those of test C and 40 others drawn to compare the solvers, the designated model errs by
7.7\% and the network alone by 8.1\%, for levers of 5,900 and 10,100. The idea of the base came from the errors on the two older
sets, so only the fresh groups are a confirmation. The lever of our first network is less stable: 4,400 and 5,100 on the
two older sets, 575 on the fresh groups. Its error is close to that of the steady solution, and the lever jumps when the
steady solution becomes accurate enough. The potential lever of 1,100 in Section~\ref{sec:rule} corrects the 11.8~s for
the speed of the machine, by the times of one penalized setting in the two sessions (41.8 and 33.9~s).

\paragraph{Times on all the test groups, in another session.}
The levers of Sections~\ref{sec:cylinders} and~\ref{sec:rule} rest on times measured on three of the 40 test groups of
each Reynolds number, extended for the marches from 10 convective times to the end of the window. In a later session,
on another
virtual machine and under a protocol frozen after these results, we timed every query whole, twice, on each of the 80
groups, and checked that the timed queries give the forces of the tables. At $\mathrm{Re} = 40$, the retained setting
takes 0.69~s
on average, from 0.62 to 0.86~s, and the network 1.05~ms: a lever of 662 (642 to 683 when the groups are resampled),
against 695 with three groups. At $\mathrm{Re} = 100$, the march to $t = 40$ takes 18.6~s on average:
16.3~s on the 29 groups where it runs at once, 24.6~s on the 11 where it starts again with a smaller time step. The
geometry acts on the time mostly through these restarts. The networks take 1.1~ms alone and 2.1~ms with the
base, for levers of 16,900 (15,600 to 18,400) and 8,900 (8,200 to 9,700).

We had required the three levers to stay in the intervals drawn from the first timings. The first does. The two
others, 1.6 and 1.5 times the announced values, leave theirs by 29 and 26\% of these values, beyond the 20\% fixed as
the limit of an unfavourable outcome: the criterion fails, in the
direction that favours the networks. The extension of the marches is not the reason: it gives 0.997 times the
whole time. The march took 1.2 times as long as in the first session, the networks 0.7 and 0.8 times: the two sides do
not follow the speed of the machine alike, and the interval of one session does not show it. At $\mathrm{Re} = 100$,
we quote the lower levers, those of the first session. The
network alone, the same at both Reynolds numbers, had been timed at 0.82 and 1.5~ms in the first two sessions; here it
takes 1.05 and 1.10~ms. In this session, the lever is 25 times higher at $\mathrm{Re} = 100$ than at $\mathrm{Re} =
40$, against 15 times across the first two. Evaluated on the 40
groups in one call, on the same core, the networks take 0.36, 0.35 and 0.60~ms per group; the solver must mesh and
factorize each group for itself.

\paragraph{Reynolds 100: groups of 4 and 16 cylinders.}
Figure~\ref{fig:sizes} adds to the 40 fresh groups of 8 two sets drawn with new seeds: 30 groups of 4 cylinders in the
rectangle of the groups of 8, like the training groups and thus half as dense, and 30 groups of 16 at the density of
the groups of 8. Thresholds, code and verdict script were frozen before any computation on them. The solver keeps its
settings; the fine part of its mesh extends 4 diameters behind the last cylinder, which by construction changes
nothing up to 8 cylinders. On two groups of 16, the finer level differs from the references by 0.5 and 2.6\%. The two
halves of the averaging window differ by 2.4\% on average at 4 cylinders and by 4.4\% at 16, where seven of the 30
groups exceed 5\% (12.6\% at most).

Four criteria were judged with 98.75\% intervals over the groups. Three are met: a lever of at least 3,000 for the
designated model at 4 (6,800; 5,500 to 8,200) and for the base of 2 to 16 at 16 (12,000; 8,000 to 14,500) and, at 16,
an error with the computed base at most 0.90 times that of the better of the two networks trained on 2 to 8 (0.77;
0.69 to 0.85). The fourth is undecided: the error with the base of 2 to 16 should be at most 1.10 times that with the
computed base, with an upper bound of at most 1.15; we measure 1.09, from 1.02 to 1.16. At 16, the base of 2 to 16
lowers the error of the designated model on 26 of the 30 groups; at 8 it raises it slightly, from 7.7 to 8.2\% (ratio
1.05, 95\% interval 1.01 to 1.10). With one seed of the correction at a time, the errors at 16 are 13.0 to 13.4\% with
the base of 2 to 8, 10.6 to 11.7\% with that of 2 to 16 and 9.6 to 11.2\% with the computed one, in this order for
each seed; those of the network alone are 13.8 to 18.2\%. Read after the verdict, no other effective Reynolds number
among 20, 25, 30 and 50 brings the steady solution below its 12.9\% at 16; at 4, a value of 25 would give 7.7\%
instead of 8.3\%.

Times are medians over ten groups of each size, two rounds, the three sizes alternated in one session; marches are
extended as above. Resampling these ten groups gives 95\% intervals of 6,500 to 7,600 for the lever of the designated
model at 4 and 11,700 to 12,500 for that of the base of 2 to 16 at 16. With this base, the lever grows with the size,
5,900, 7,700 and 12,000, because the march does: averaged over $[25, 40]$, it takes 5.4, 9.4 and 23.0~s at 4, 8 and 16
cylinders, against 1.0, 1.2 and 1.9~ms for the networks with a base. Restarts account for part of this growth: at 16,
21 of the 30 marches at the setting of the labels start again with a time step smaller by a fifth, against none at 4,
which multiplies the mean number of steps up to $t = 40$ by 1.38.

How firm is the lever of 12,000 at 16? The march to $t = 40$ behind it is retained in 59\% of the resamples of the
groups; with the restarts resampled too, the 95\% interval is 8,600 to 13,100. Started at the smaller time step, the
marches would give 10,900, or 8,800 with an interpolated time. The window $[26, 34]$, chosen on two older sets of
groups of 8 (see below), would be accurate enough and give 10,500; judged against the first half of the window of the
references, the march to $t = 30$ would be, and give 9,200. We therefore quote about 9,000 to 12,000. If the solver
must match the 90th percentile of the errors instead of their mean, the lever is 4,500 for the designated model at 4
and 6,100 for the base of 2 to 16 at 16; at 8 it does not change.

A first timing session was discarded whole and run again, before any error on the new groups had been read: the clock
by which we check that the core is free advances by steps of 10~ms, too coarse for the networks. The discarded session
gave levers of 6,800 and 12,100.

\paragraph{Reynolds 100: at a fixed budget.}
Our design compares labels at a fixed number of groups. What would a fixed budget of simulation favour? Between
penalized and body-fitted labels, there is no trade-off: the second are 13 times cheaper on groups of 8 and about
twice as accurate. The learned base
costs 1.6 core-hours, the price of about 500 more labelled groups. If the error kept falling as it does from 400 to
1,600 groups, these groups would bring the network alone from 8.3 to 8.0\% (7.8 to 8.2\% with the interval on this
fall), against 7.7\% with the
base. This is an estimate, not a measurement, and 40 test groups could not separate the two. We did not look for the
best mixture of fidelities~\citep{setinek2026compute}.

\begin{table}[t]
  \centering
  \small
  \setlength{\tabcolsep}{4pt}
  \caption{Errors on the 40 test groups of 8 cylinders, by several measures, in percent. Mean, median, 90th percentile, mean of the ten worst groups and worst group: relative $L^2$ error of the drag ratios of a group. Shielded (another
  body upstream within one diameter laterally) and exposed: root-mean-square error over the bodies, in units of the drag of an isolated cylinder. Levers: the solver must be at least as accurate as the network on the measure of the
  column, by Eq.~\eqref{eq:frontier}. Read afterwards in the archived outputs, not part of a frozen criterion.}
  \label{tab:measures}
  \begin{tabular}{@{}l*{7}{r}@{}}
    \toprule
    & Mean & Median & 90th & Ten worst & Worst & Shielded & Exposed \\
    \midrule
    \multicolumn{8}{@{}l}{\emph{$\mathrm{Re} = 40$}} \\
    Network alone, 600 groups & 2.7 & 2.5 & 3.8 & 3.9 & 5.2 & 3.3 & 1.6 \\
    Coarsest mesh, 2 iterations, 0.47~s & 3.0 & 3.0 & 3.7 & 3.7 & 4.0 & 1.9 & 3.2 \\
    Second mesh, 2 iterations, 0.57~s & 1.0 & 0.9 & 1.4 & 1.4 & 1.6 & 1.1 & 0.7 \\
    Lever, network alone & 695 & 695 & 573 & 573 & 573 & 573 & 695 \\
    \addlinespace[3pt]
    \multicolumn{8}{@{}l}{\emph{$\mathrm{Re} = 100$}} \\
    Network alone, 1,600 groups & 8.3 & 7.8 & 12.2 & 12.5 & 21.4 & 9.6 & 4.0 \\
    With a learned base, 1,600 groups & 7.7 & 7.6 & 12.1 & 12.2 & 17.4 & 9.2 & 3.7 \\
    March, $[20, 30]$, 11.8~s & 8.4 & 7.4 & 13.2 & 13.7 & 18.6 & 9.5 & 5.2 \\
    March, $[25, 40]$, 15.7~s & 6.6 & 5.8 & 10.1 & 11.0 & 18.1 & 7.7 & 4.2 \\
    March, $[25, 50]$, 19.3~s & 5.4 & 4.9 & 9.5 & 9.4 & 15.4 & 6.4 & 3.6 \\
    Lever, network alone & 10,300 & 7,800 & 10,300 & 10,300 & 2,000 & 7,800 & 12,700 \\
    Lever, with a learned base & 6,000 & 4,500 & 6,000 & 6,000 & 6,400 & 6,000 & 7,400 \\
    \bottomrule
  \end{tabular}
\end{table}

\paragraph{Reynolds 100: what the levers and the ranking depend on.}
The averaging windows of the competitor were fixed in advance. We then read every window with integer bounds, at least 3
convective times long, in the same marches, and chose for each model the cheapest admissible one on the two older sets:
$[24, 36]$ for the designated model, $[26, 34]$ for the network alone. With both added to the list, the second suffices
for either model on the fresh groups, in 13.5~s: the levers become 5,200 and 8,900. Chosen on the fresh groups
themselves, to the benefit of the classical side, the windows would give 4,800 and 7,500. Once the transient has
passed, one shedding cycle is enough at this accuracy: over $[28, 34]$, for the same time, the error is 7.1\%.

The drag ratios of our first network, learned with the short-time normalization, are multiplied by 0.989 before they
are compared with the new references, and our references at 16 points per diameter by 0.981. Without this constant, the
network would err by 12.7\% on the fresh groups, the steady solution would no longer be accurate enough, and the lever
would be 2,400 instead of 575.

The ranking of the models depends on the reference. On test C, judged by our references at 16 points per diameter, the
network trained on 400 groups errs by 11.0\% with our labels (11.1\% before these constants) and by 12.6\% with the new
ones, and the designated model by 11.2\%. Three facts support the new references: the published benchmark, the second code, and our penalized solver itself, which
approaches them when it is refined (14.1\%, 10.2\% and 5.8\% at 8, 12 and 16 points per diameter, on the four groups of the pilot).
Against the new references, the error of our first network on test C has a component of 6.5 points along the bias of its
labels and a remainder of 9.2\%; with the new labels, the component is $-1.2$ points and the remainder 7.9\%.

\paragraph{Reynolds 100, first protocol: more data with penalized labels.}
Three experiments, each frozen before measurement, had tested whether the gap of Section~\ref{sec:rule} was one of
coverage. Our penalized solver gave the labels, the references at 16 points per diameter and the classical times
(Table~\ref{tab:re100first}). Averaging the predictions of three seeds lowers the error of the network alone from
14.7\% to 12.6\% on the test of the rule (set A). Trained on nested sets of 100, 200 and 400 groups and tested on 40
fresh groups (set B), it errs by 12.2\%, 11.2\% and 10.6\%: the error falls as $n^{-0.10}$. A confirmation with three new
seeds on 40 other fresh groups (set C) gives 11.1\% (95\% interval 10.1 to 12.1\%), and the three sets together 11.0\%
(10.4 to 11.6\%): the 10\% target is missed by about one point. At this error the network takes 0.9~ms. The penalized
solver takes 18.4~s, interpolated in log-log between the settings at 6 and 8 points per diameter (13.3\% and 9.8\%). This
is 20,800 times more (21,300 on the 120 groups, 95\% interval 16,900 to 26,900); by Eq.~\eqref{eq:frontier}, the setting
at 8 points per diameter (26.4~s) gives a lever of 29,900. The labels and the training, 16.6 core-hours, were repaid
after about 2,300 queries. A coarse simulation at 4 points per diameter, given to the network as input and starting
point, lowers the error to 10.3\%. It costs one simulation per query, which caps the lever at 6.7. Physical inputs (wake
profiles, the mean velocity around each body as an auxiliary target) did not help at equal data.

The error of a classical setting moves by more than a point from one test set of 40 groups to the next: a lever read at a
fixed target, such as the potential lever, depends on the sample. The levers at the learned error are close on sets B
and C (17,700 and 20,800). Evaluated afterwards on the three sets, the network with new seeds errs by 11.3\%, 10.5\% and
11.1\% on A, B and C, for levers of 23,800, 19,600 and 20,800. Over the 120 groups, the classical settings of the table
err by 13.3\%, 9.7\%, 7.9\% and 5.3\%. The intervals come from 10,000 paired resamples of the 120 groups, each of which
recomputes the learned error, the classical errors and the interpolated time. Sets A and B had served earlier choices
(this recipe was chosen on B), so only C is a confirmation.

\begin{table}[t]
  \centering
  \small
  \setlength{\tabcolsep}{4pt}
  \caption{Forty groups of 8 cylinders at $\mathrm{Re} = 40$, drawn after the protocol was frozen, against the steady
  references: mean and maximal error on the drag ratios of a group, time per group on a pinned CPU core (medians of
  nine measurements, three rounds over three of the groups, alternated in one session; meshing included for the steady
  solver), lever against the cheapest
  classical setting at least as accurate, and number of queries that repays the labels and the training (breakeven).
  Steady settings are named by their three mesh sizes in diameters (on the cylinders, around the group, far away) and
  their Newton iterations. The network alone averages the predictions of three seeds, its lever follows
  Eq.~\eqref{eq:frontier} on the mean error, and its breakeven counts three trainings. The errors of the designated
  model are means over three seeds, its lever follows the rule on mean and maximal errors of
  Appendix~\ref{app:cylinders}, and its breakeven counts one training. $^{a}$~Setting retained for the network alone
  trained on steady labels (in 98\% of the resamples of the groups with 600 training groups, in all of them with
  2,400). $^{b}$~Setting retained for the three other models.
  $^{c}$~Retained in 54\% of the resamples. $^{d}$~Time of the same network trained on 600 groups, not measured again.}
  \label{tab:steadyforty}
  \begin{tabular}{@{}>{\raggedright\arraybackslash}p{6.0cm}rrrrr@{}}
    \toprule
    & \multicolumn{2}{c}{Error (\%)} & & & \\
    \cmidrule(lr){2-3}
    Model or setting & mean & max & Time & Lever & Breakeven \\
    \midrule
    \multicolumn{6}{@{}l}{\emph{Learned, labels from the steady solver}} \\
    network alone, 600 groups & 2.7 & 5.2 & 0.82~ms & 695 & 3,605 \\
    network alone, 2,400 groups & 1.9 & 3.2 & 0.82~ms$^{d}$ & 695 & 8,281 \\
    designated model, 600 groups & 4.8 & 9.9 & 9.0~ms & 36 & 4,248 \\
    \addlinespace[2pt]
    \multicolumn{6}{@{}l}{\emph{Learned, time-marching labels (first protocol)}} \\
    network alone & 4.1 & 7.7 & 0.92~ms & 347$^{c}$ &  \\
    designated model & 6.6 & 12.9 & 8.9~ms & 36 &  \\
    \addlinespace[2pt]
    \multicolumn{6}{@{}l}{\emph{Classical, steady finite elements on a body-fitted mesh}} \\
    0.35, 1.4, 4; no Newton iteration & 10.2 & 15.1 & 0.24~s & & \\
    \quad same, 1 iteration$^{b}$ & 4.1 & 9.3 & 0.32~s & & \\
    \quad same, 2 iterations & 3.0 & 4.0 & 0.47~s & & \\
    \quad same, converged & 3.0 & 4.0 & 0.90~s & & \\
    0.25, 1.0, 4; no Newton iteration & 8.9 & 15.3 & 0.30~s & & \\
    \quad same, 1 iteration & 3.9 & 9.7 & 0.41~s & & \\
    \quad same, 2 iterations$^{a}$ & 1.0 & 1.6 & 0.57~s & & \\
    \quad same, converged & 0.8 & 1.4 & 0.99~s & & \\
    0.18, 0.8, 4; 2 iterations & 0.6 & 1.5 & 0.82~s & & \\
    \quad same, converged & 0.4 & 0.8 & 1.6~s & & \\
    0.125, 0.6, 4; converged & 0.4 & 0.5 & 3.0~s & & \\
    \bottomrule
  \end{tabular}
\end{table}

\begin{table}[t]
  \centering
  \small
  \setlength{\tabcolsep}{4pt}
  \caption{Groups of cylinders at $\mathrm{Re} = 40$, first protocol (models trained on time-marching labels). Mean
  error on the drag ratios of a group, on the test groups fixed
  before training: 40 groups of 8 bodies, 20 of 16 and 10 of 24, outside the training range of 2 to 16 bodies; three
  seeds for the learned models; six new groups of 8 for the classical settings, on which the designated model errs by
  5.45\%. Settings from rest average the forces over the convective times in brackets. Times per group of 8 on a pinned
  CPU core, alternated in one session (medians of nine measurements, three rounds over three of the six groups) or,
  marked $^*$, from earlier sessions, when the
  same code ran about 1.4 times faster (15.3~s for 8 points per diameter over $[20, 30]$); two settings from rest were
  not timed in the alternated session. Errors of the classical settings and levers are taken against
  references computed like the labels; Table~\ref{tab:steady} gives the errors and levers against the steady
  references. Lever of the designated model against the cheapest penalized setting at least as accurate on the six
  groups (6 points per diameter, $[10, 15]$). Marked $^\dagger$: a later session, alternated in
  the same way, in which the same code ran 1.8 times faster (2.9~s for 6 points per diameter over $[10, 15]$; a lever
  of 436 for the designated model); the network alone with its three seeds averaged errs by 3.3\% on the six groups,
  and its lever is taken against the setting at 7 points per diameter over $[15, 20]$.}
  \label{tab:cylinders}
  \begin{tabular}{@{}>{\raggedright\arraybackslash}p{6.2cm}rrrrr@{}}
    \toprule
    & \multicolumn{3}{c}{Error (\%)} & & \\
    \cmidrule(lr){2-4}
    Model or setting & $N = 8$ & 16 & 24 & Time & Lever \\
    \midrule
    \multicolumn{6}{@{}l}{\emph{Learned, relative pair geometry}} \\
    designated: wake bias and cheap model & 5.8 & 9.3 & 13.1 & 11.7~ms & 446 \\
    wake bias only & 5.2 & 8.1 & 12.0 & 0.31~ms$^*$ & \\
    cheap model only & 4.7 & 6.8 & 10.7 & & \\
    neither & 4.0 & 6.9 & 10.4 & & \\
    \quad three seeds averaged & & & & 0.77~ms$^\dagger$ & 8,600$^\dagger$ \\
    \addlinespace[2pt]
    \multicolumn{6}{@{}l}{\emph{Controls}} \\
    absolute positions, wake bias and cheap model & 12.5 & 20.6 & 28.6 & & \\
    cheap wake model alone & 27.1 & 31.7 & 38.4 & & \\
    \addlinespace[2pt]
    \multicolumn{6}{@{}l}{\emph{Classical, penalized pseudo-spectral simulation}} \\
    labels: 12 points per diameter, from rest, $[20, 30]$ & ref. & & & 54.7~s$^*$ & \\
    8 points per diameter, from rest, $[20, 30]$ & 2.9 & & & 21.1~s & \\
    \quad same, $[20, 25]$ & 2.8 & & & & \\
    \quad same, $[15, 20]$ & 2.3 & & & 14.2~s & \\
    \quad same, $[10, 15]$ & 3.8 & & & 7.2~s$^\dagger$ & \\
    7 points per diameter, from rest, $[15, 20]$ & 3.2 & & & 6.7~s$^\dagger$ & \\
    \quad same, $[10, 15]$ & 4.1 & & & 4.8~s$^\dagger$ & \\
    6 points per diameter, from rest, $[20, 30]$ & 5.0 & & & & \\
    \quad same, $[15, 20]$ & 4.1 & & & 6.7~s & \\
    \quad same, $[10, 15]$: cheapest at least as accurate & 4.7 & & & 5.2~s & \\
    5 points per diameter, from rest, $[15, 20]$ & 6.8 & & & 3.9~s & \\
    warm start, 8 points per diameter & 9.4 & & & 7.6~s$^*$ & \\
    warm start, 12 points per diameter & 7.4 & & & 27.6~s$^*$ & \\
    Newton--Krylov, not converged, two groups & 8.8 & & & 310.6~s$^*$ & \\
    \bottomrule
  \end{tabular}
\end{table}

\begin{table}[t]
  \centering
  \small
  \setlength{\tabcolsep}{4pt}
  \caption{Six groups of 8 cylinders at $\mathrm{Re} = 40$ against the steady references, first protocol (models
  trained on time-marching labels): mean and maximal error on
  the drag ratios of a group, mean error against the references computed like the labels, time per
  group on a pinned CPU core (medians of nine measurements, three rounds over three of the groups, alternated in one
  session; meshing included for the steady
  solver) and lever against the cheapest classical setting at least as accurate under the rule of
  Appendix~\ref{app:cylinders}. Steady settings are named by their three mesh sizes in diameters (on the cylinders,
  around the group, far away) and their Newton iterations. Learned errors: mean of three seeds for the designated
  model, mean prediction of three seeds for the network alone.}
  \label{tab:steady}
  \begin{tabular}{@{}>{\raggedright\arraybackslash}p{6.4cm}rrrrr@{}}
    \toprule
    & \multicolumn{2}{c}{Steady ref. (\%)} & Labels' & & \\
    \cmidrule(lr){2-3}
    Model or setting & mean & max & ref. (\%) & Time & Lever \\
    \midrule
    \multicolumn{6}{@{}l}{\emph{Learned}} \\
    designated: wake bias and cheap model & 5.9 & 8.0 & 5.5 & 9.4~ms & 47 \\
    network alone, three seeds averaged & 4.2 & 4.9 & 3.3 & 0.95~ms & 460 \\
    \addlinespace[2pt]
    \multicolumn{6}{@{}l}{\emph{Classical, steady finite elements on a body-fitted mesh}} \\
    0.35, 1.4, 4; no Newton iteration & 9.5 & 10.6 & 11.4 & 0.24~s & \\
    \quad same, 1 iteration & 5.0 & 11.4 & 7.8 & 0.38~s & \\
    \quad same, 2 iterations: cheapest at least as accurate & 3.5 & 4.3 & 6.2 & 0.44~s & \\
    0.25, 1.0, 4; 2 iterations & 1.2 & 3.5 & 4.5 & 0.66~s & \\
    \quad same, converged & 0.7 & 1.1 & 4.1 & 1.1~s & \\
    0.18, 0.8, 4; converged & 0.4 & 0.5 & 3.7 & 1.7~s & \\
    0.09, 0.45, 3; converged & 0.2 & 0.2 & 3.7 & 4.6~s & \\
    0.045, 0.22, 2; converged & 0.1 & 0.1 & 3.7 & 18.3~s & \\
    \addlinespace[2pt]
    \multicolumn{6}{@{}l}{\emph{Classical, penalized pseudo-spectral simulation from rest}} \\
    5 points per diameter, $[15, 20]$ & 10.1 & 11.2 & 6.8 & 2.6~s & \\
    6 points per diameter, $[10, 15]$ & 7.2 & 9.0 & 4.7 & 3.4~s & \\
    \quad same, $[15, 20]$ & 7.4 & 8.7 & 4.1 & 4.8~s & \\
    7 points per diameter, $[10, 15]$ & 6.4 & 8.6 & 4.1 & 5.8~s & \\
    \quad same, $[15, 20]$ & 6.5 & 7.8 & 3.2 & 7.8~s & \\
    8 points per diameter, $[10, 15]$ & 5.5 & 8.0 & 3.8 & 8.8~s & \\
    \quad same, $[15, 20]$ & 5.5 & 7.1 & 2.3 & 11.5~s & \\
    \bottomrule
  \end{tabular}
\end{table}

\begin{table}[t]
  \centering
  \small
  \setlength{\tabcolsep}{4pt}
  \caption{Groups of 8 cylinders at $\mathrm{Re} = 100$: mean drag error against converged body-fitted references. Fresh:
  40 groups drawn after the design was frozen. All: 120 groups, these 40, the groups of test C and 40 others drawn to
  compare the solvers. Learned models: mean prediction of three seeds, trained on groups of 2 to 8 bodies; the last one
  was designated in advance. Classical settings: the steady solution and the marches that no cheaper setting beats below
  11\%, all on one mesh with cubic velocities, with the averaging window in convective times; the window $[25, 50]$ gives
  the labels. Times per group on a pinned CPU core, medians of nine measurements in one session, extended for the marches
  to the end of their window. Levers on the fresh groups: by Eq.~\eqref{eq:frontier} on the settings fixed in advance,
  and with a classical time interpolated between the two settings that bracket the learned error.}
  \label{tab:re100}
  \begin{tabular}{@{}>{\raggedright\arraybackslash}p{6.2cm}rrrrr@{}}
    \toprule
    & \multicolumn{2}{c}{Error (\%)} & & \multicolumn{2}{c}{Lever} \\
    \cmidrule(lr){2-3} \cmidrule(l){5-6}
    Model or setting & Fresh & All & Time & Eq.~\eqref{eq:frontier} & interp. \\
    \midrule
    \multicolumn{6}{@{}l}{\emph{Learned, labels of our penalized solver}} \\
    Network alone, 400 groups & 13.1 & 12.2 & 1.5~ms & 575 & 575 \\
    \addlinespace[2pt]
    \multicolumn{6}{@{}l}{\emph{Learned, labels of the body-fitted solver}} \\
    Network alone, 400 groups & 10.0 & 9.5 & 1.5~ms & 7,800 & 5,400 \\
    Network alone, 1,600 groups & 8.3 & 8.1 & 1.5~ms & 10,300 & 7,900 \\
    With a learned steady base, 400 groups & 8.9 & 8.6 & 2.6~ms & 4,500 & 4,000 \\
    With a learned steady base, 1,600 groups & 7.7 & 7.7 & 2.6~ms & 6,000 & 5,000 \\
    \addlinespace[2pt]
    \multicolumn{6}{@{}l}{\emph{Classical, finite elements on a body-fitted mesh}} \\
    Steady solution, one adjusted viscosity & 12.8 & 12.7 & 0.87~s & & \\
    March, $[10, 20]$ & 10.3 & 10.7 & 7.7~s & & \\
    March, $[20, 30]$ & 8.4 & 8.7 & 11.8~s & & \\
    March, $[25, 40]$ & 6.6 & 6.9 & 15.7~s & & \\
    March, $[25, 50]$ (labels) & 5.4 & 5.8 & 19.3~s & & \\
    March, $[30, 60]$ & 4.4 & 4.8 & 22.9~s & & \\
    \bottomrule
  \end{tabular}
\end{table}

\begin{table}[t]
  \centering
  \small
  \setlength{\tabcolsep}{4pt}
  \caption{First protocol at $\mathrm{Re} = 100$, groups of 8 cylinders: mean drag error against penalized references at 16 points per diameter,
  on three test sets of 40 groups: A, the test of the rule; B and C, fresh groups drawn for the test with more data
  and for its confirmation. Learned models: mean prediction of three seeds, after training on nested sets of groups
  of 2 to 8 bodies. Classical settings average the forces over the convective times in brackets. Times per group on a
  pinned CPU core: classical settings in the session of test C, learned models in the session of their lever. Lever
  at the error of the learned model on the test set in parentheses, the classical time being interpolated in log-log
  between the two settings that bracket this error; the coarse simulation counts in the learned time. The network
  with three new seeds was evaluated on A and B after its confirmation on C.}
  \label{tab:re100first}
  \begin{tabular}{@{}>{\raggedright\arraybackslash}p{5.9cm}rrrrr@{}}
    \toprule
    & \multicolumn{3}{c}{Error (\%) on test} & & \\
    \cmidrule(lr){2-4}
    Model or setting & A & B & C & Time & Lever \\
    \midrule
    \multicolumn{6}{@{}l}{\emph{Learned: network alone}} \\
    100 training groups & & 12.2 & & & \\
    200 training groups & 12.6 & 11.2 & 11.8 & & \\
    400 training groups & & 10.6 & 11.2 & 1.1~ms & 17,700 (B) \\
    400 training groups, three new seeds & 11.3 & 10.5 & 11.1 & 0.9~ms & 20,800 (C) \\
    \addlinespace[2pt]
    \multicolumn{6}{@{}l}{\emph{Learned: network on a coarse simulation at 4 points per diameter}} \\
    100 training groups & & 11.6 & & & \\
    200 training groups & 11.2 & 11.1 & & 3.6~s & 7.7 (A) \\
    400 training groups & & 10.3 & 10.7 & 3.5~s & 6.2 (B) \\
    \addlinespace[2pt]
    \multicolumn{6}{@{}l}{\emph{Classical, penalized pseudo-spectral simulation}} \\
    6 points per diameter, $[30, 60]$ & 13.9 & 12.8 & 13.3 & 10.8~s & \\
    8 points per diameter, $[30, 60]$ & 10.5 & 8.9 & 9.8 & 26.4~s & \\
    12 points per diameter, $[30, 60]$ & 8.1 & 7.5 & 8.2 & 98.3~s & \\
    12 points per diameter, $[50, 90]$ (labels) & 4.9 & 5.6 & 5.4 & 147.5~s & \\
    \bottomrule
  \end{tabular}
\end{table}

\section{Compressibility of the interactions}
\label{app:compression}

These pilots ask, first without learning and then with learned models, whether the interactions of
Section~\ref{sec:carry} compress under a hierarchy of boxes. Each ran under a protocol frozen before measurement; with
two grids or three seeds, none is labelled more than supported.

\begin{figure}[t]
  \centering
  \includegraphics[width=\linewidth]{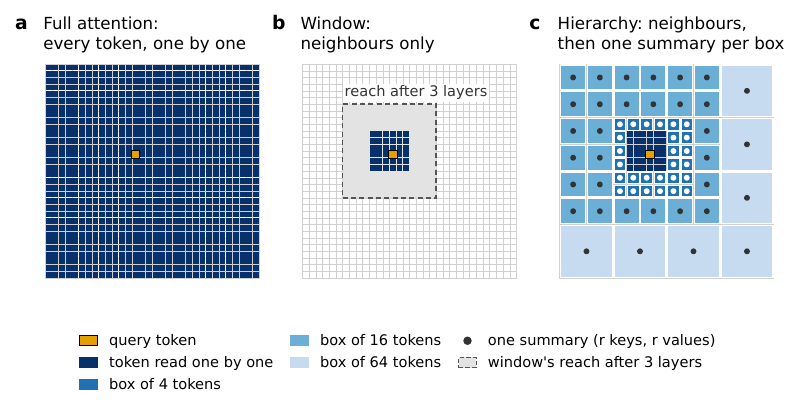}
  \caption{What a token reads in one attention layer, on $32 \times 32 = 1{,}024$ tokens (query token in orange).
  (a)~Full attention reads every token. (b)~A window reads the tokens of the leaf boxes ($2 \times 2$ tokens) that
  touch its own, 36 at most; after three layers, information has travelled across $14 \times 14$ tokens, 19\% of the
  domain here and 4.8\% at 4{,}096 tokens. (c)~The hierarchy reads the same neighbours one by one, then one summary
  of $r$ keys and $r$ values for each box of the interaction list of the fast multipole method, boxes of 4, 16 and 64
  tokens: 82 sources per token on average (33 neighbours, 49 boxes) instead of 1{,}024, and the whole domain at every
  layer.}
  \label{fig:reads}
\end{figure}

\paragraph{Without learning.}
We apply $u = Kf$ on an $n \times n$ grid of the unit square ($N = n^2$ tokens, quadrature weight $h^2$) to 32 fields
of one to six Gaussian bumps plus white noise, for four kernel families: a power law $(r^2 + h^2/4)^{-\alpha/2}$; an
attenuated kernel $e^{-\tau}/(r^2 + h^2/4)$, with $\tau$ the optical depth along the segment through a medium with four
Gaussian spots; the scalar Oseen kernel $e^{\mathrm{Re}(\Delta x - \rho)/2} K_0(\mathrm{Re}\,\rho/2)/(2\pi)$, whose
wake points downstream; and a Prandtl--Glauert kernel. Each compression reads a budget of entries per token: global
anchors, taken as the best rank-$M$ approximation of $K$, which bounds any compression by a fixed set of anchors; a
window of exact neighbours; or a hierarchy of boxes (Figure~\ref{fig:reads}), with the near boxes exact and each far box of the interaction list
summarized by Lagrange interpolation on $p \times p$ Chebyshev nodes ($p^2 = 1$ or 4). Its cost is the smallest budget
that reaches a 1\% mean relative error. At 4{,}096 tokens, the hierarchy needs 6.88, 7.15 and 6.47 times fewer entries
than the better competitor for the power-law ($\alpha = 2$), attenuated ($\tau_L = 0.3$) and Prandtl--Glauert
($M = 0.7$) kernels, against 2.67, 2.65 and 2.48 at 1{,}024 tokens. The gain needs a kernel that is neither local
nor globally smooth: it shrinks to 1.62 for a strongly attenuated kernel ($\tau_L = 30$), where a window of neighbours
comes close, and reverses to 0.68 for a slowly decaying power law ($\alpha = 0.5$), where global anchors suffice. For
the Oseen kernel, square boxes need more
entries than the better competitor (0.59 at $\mathrm{Re} = 10$, its best value). A second probe builds binary trees
with leaves of at most 16 tokens and replaces each admissible block by its best approximation of rank 1, 2 or 4. We then align the tree and the admissibility on the flow, with the weighted norm of \citet{leborne2003hmatrices,leborne2005hierarchical} or the convection tubes of
\citet{saunier2025hierarchical}, both designed for inverses of discretized convection--diffusion operators and
adapted here to the Oseen kernel, or with a parabolic rule of ours. The best aligned partition needs 7.27 times fewer entries
than the better competitor at $\mathrm{Re} = 100$ and 11.65 times at $\mathrm{Re} = 1{,}000$, at 4{,}096 tokens;
against square boxes with the same block approximation, the gain is 1.13 and 2.89.

\begin{figure}[t]
  \centering
  \includegraphics[width=\linewidth]{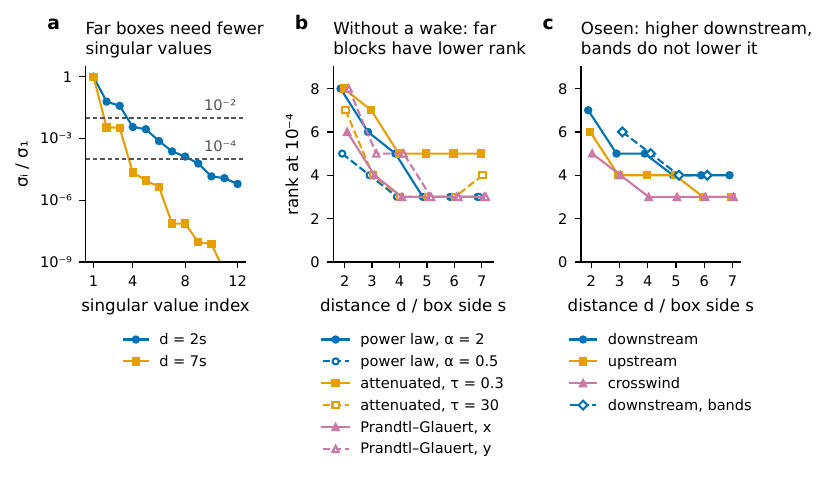}
  \caption{Rank of the block that links two boxes of $8 \times 8$ tokens on the grid of 4{,}096 tokens, against the
  distance $d$ between their centres in units of their side $s$; nothing is learned. (a)~Singular values of the
  block of the power law ($\alpha = 2$) at $d = 2s$ and $7s$: the rank at a tolerance is the number above it.
  (b)~Kernels without a wake: rank at $10^{-4}$. (c)~Oseen kernel at $\mathrm{Re} = 100$, flow along $x$: target
  downstream, upstream or crosswind of the source, square boxes, and bands of $16 \times 4$ tokens aligned with the
  flow. Ranks are integers; points are offset horizontally for legibility.}
  \label{fig:rank}
\end{figure}

\paragraph{Rank against distance.}
A hierarchy pays off when the block that links two distant boxes has a low rank, the number of quantities that
summarize the source box as seen from the target box: $r$ such quantities cost $r(m + p)$ entries instead of $mp$ for
$m$ targets and $p$ sources. Figure~\ref{fig:rank} measures this rank on the same grid and kernels, for boxes of
$8 \times 8$ tokens whose centres lie two to seven sides apart. Without a wake, far blocks have a lower rank at
$10^{-4}$: from 8 to 3 for the power law ($\alpha = 2$), from 8 to 5 for the attenuated kernel ($\tau_L = 0.3$) and
from 6 to 3 for the Prandtl--Glauert kernel. The Oseen wake keeps blocks downstream at a higher rank than crosswind
ones (5 against 3 at four sides), and bands of as many tokens aligned with the flow do not lower it (5 against 5).
The rank of a single block thus does not explain the gain of the aligned partitions above; we did not measure where
this gain comes from.

\paragraph{With learning.}
Three pilots train every arm with the same data, budget and three seeds. On the power-law operator, a hierarchy with
rank-one far summaries, imposed from the start of training, reaches 0.54 times the test error of full attention for
$\alpha = 3$, and 1.02 times for $\alpha = 0.5$, at 0.47 times the inference time of full attention; removing the farthest level of the hierarchy leaves
the error of the short-range kernel unchanged (0.94 times) and multiplies that of the long-range kernel by 1.65, as the
decay of each kernel predicts. On radiative transfer at 4{,}096 tokens, H1 (median error 0.117) is 1.66 times more
accurate than Transolver-style slices interpolated to its cost (0.194 and 0.201 for 128 and 256 slices, which bracket
its cost). On the scalar Oseen operator at $\mathrm{Re} = 1{,}000$ and 1{,}024 tokens, a learned partition aligned with
the wake by the weighted norm of Le Borne halves the error of square boxes at equal time (ratio 1.97, time ratio 1.01)
and is 2.36 times more accurate than slices brought to its time. These models learn their weights; the hierarchy, the
partition and, where stated, the decay law are imposed.

\end{document}